\documentclass[10pt,twocolumn,letterpaper]{article}
\usepackage[pagenumbers]{cvpr}
\usepackage[T1]{fontenc}
\usepackage{flushend} 

\usepackage{microtype}
\usepackage{multirow,array,tabularx}
\usepackage{listings,needspace,placeins}
\usepackage[ruled]{algorithm}
\usepackage{algpseudocode}
\graphicspath{{figures/}}
\definecolor{cvprblue}{rgb}{0.21,0.49,0.74}
\usepackage[breaklinks,colorlinks,allcolors=cvprblue]{hyperref}
\hypersetup{
  pdftitle={JudgeJEPA: Outcome-Aware Latent World Modeling via Group-Relative Feedback},
  pdfauthor={Qingchen Xie, Shengwen Zheng, Fan Yang, Yufei Guo},
  pdfsubject={Research preprint with supplementary material}
}
\def\confName{CVPR}
\def\confYear{2027}
\title{JudgeJEPA: Outcome-Aware Latent World Modeling via Group-Relative Feedback}
\author{
Qingchen Xie\textsuperscript{*,1}\quad
Shengwen Zheng\textsuperscript{*,2}\quad
Fan Yang\textsuperscript{\textdagger,1}\quad
Yufei Guo\textsuperscript{\textdagger,3}\\[4pt]
{\normalsize\textsuperscript{1}Tsinghua University}\\
{\normalsize\textsuperscript{2}National University of Defense Technology}\\
{\normalsize\textsuperscript{3}Intelligent Science \& Technology Academy of CASIC}
}
\date{}
\begin{document}
\maketitle
\begingroup
\renewcommand{\thefootnote}{\fnsymbol{footnote}}
\footnotetext[1]{Equal contribution.}
\footnotetext[2]{Corresponding authors.}
\endgroup

\begin{abstract}
Learning predictive world models in latent space has emerged as a prominent paradigm for physical reasoning and control. However, conventional future representation matching mainly relies on uniform supervision: pointwise regression treats patches, timesteps, and feature dimensions indiscriminately, diluting learning signals across task-irrelevant variations while underemphasizing the physical interactions and task-relevant dynamics that determine embodied outcomes. We term this limitation the \textbf{uniform supervision problem}. To address it, we introduce \textbf{JudgeJEPA}, a framework that enables latent world models to learn from semantic judgments of their own predictions. A conditional flow-matching decoder generates diverse trajectory hypotheses from JEPA-predicted representations, which are rendered into interpretable visual outcomes for a multimodal large language model to assess their physical plausibility and task relevance. To transform these evaluative, potentially miscalibrated judgments into effective supervision while exploiting the informative contrasts offered by unsuccessful hypotheses, we further propose \textbf{JudgeGRFO}, which integrates semantic judgments and geometric feedback into group-relative preferences. These preferences guide reward-weighted flow matching toward higher-quality trajectories, propagating outcome-level feedback back into latent predictive learning. Extensive experiments on EgoDex, Physion, Maze, and MazeR demonstrate state-of-the-art or competitive performance in egocentric trajectory forecasting, physical reasoning, and visual planning, establishing \textbf{outcome-aware predictive learning} as a promising paradigm for advancing latent world models beyond conventional representation matching.
\end{abstract}
    

\section{Introduction}
\label{sec:intro}

Learning to anticipate how the physical world evolves is a central ingredient of visual reasoning and control. Joint-Embedding Predictive Architectures (JEPAs) have established an appealing route toward this goal: instead of spending model capacity reconstructing unpredictable pixel-level details, they predict future observations in a compact representation space that can retain the structure relevant to visual dynamics~\cite{assran2023ijepa}. The potential of this approach has grown with scale. V-JEPA 2 learns from over a million hours of internet videos and, after adaptation with fewer than 62 hours of robot interaction videos, supports zero-shot, image-goal-driven manipulation on real robots~\cite{assran2025vjepa2}. Subsequent advances in dense video representations and latent dynamics further demonstrate the versatility of representation-space prediction for physical understanding and planning~\cite{murlabadia2026vjepa21,zhou2025dinowm,maes2026lewm}. These advances establish latent prediction as a powerful foundation, while sharpening a fundamental question: \emph{what should a world model learn to predict accurately?}

A key limitation lies in the supervision used to adapt predictive dynamics. Common future-embedding objectives minimize aggregated, pointwise discrepancies between predicted and target representations, often assigning the same loss weight to spatial tokens, prediction times, or feature coordinates regardless of their influence on the task. We refer to this mismatch as the \emph{uniform supervision problem}. In embodied settings, the significance of a prediction error is highly nonuniform: a small deviation around contact may determine whether an object is grasped or pushed successfully, while a much larger discrepancy in the background may leave the outcome unchanged. Thus, reducing latent prediction error and preserving the interactions that govern task success are related but distinct objectives. The observed future provides a valuable training target, yet its representation alone does not specify the relative importance of alternative predicted outcomes. This motivates an \emph{outcome-aware} criterion that evaluates the consequences of prediction, rather than relying exclusively on feature-space agreement.

\begin{figure*}[t]
    \centering
    \includegraphics[width=0.99\textwidth]{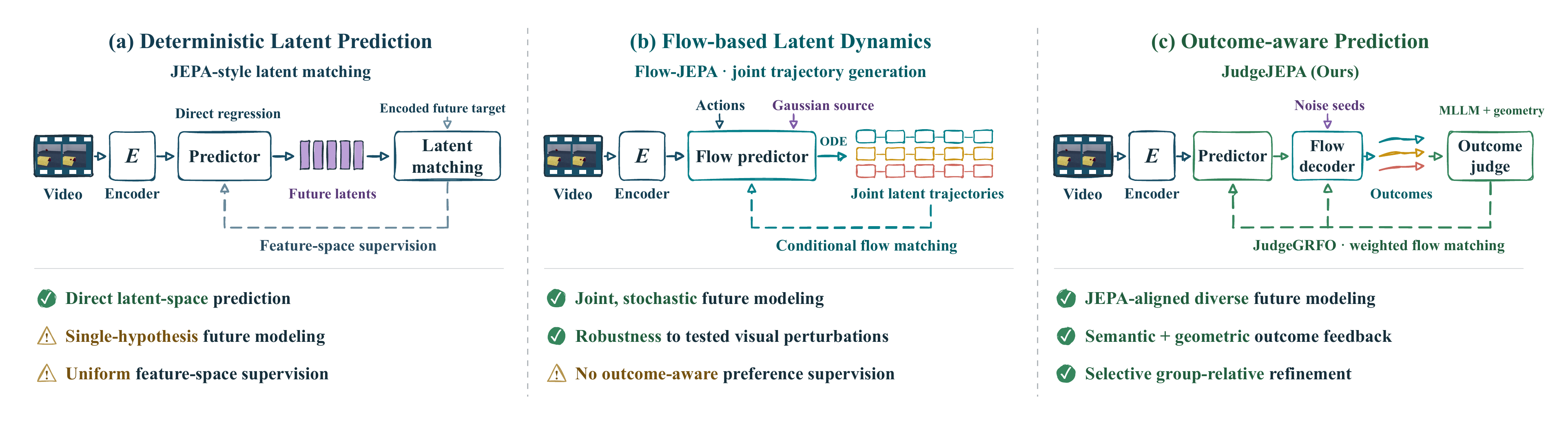}
    \caption{\textbf{From latent agreement to outcome-aware predictive learning.}
    (a) Conventional latent matching supervises predicted future representations through an aggregated feature-space loss, without explicitly weighting their task consequences.
    (b) Conditional flow generation exposes diverse candidate futures, but diversity alone does not determine which hypotheses to favor.
    (c) \textbf{JudgeJEPA} renders candidate trajectories into observable evidence and combines multimodal judgments with geometric assessments to produce group-relative quality weights. These weights guide conditional flow-matching updates and propagate outcome-level feedback into the JEPA-conditioned predictor. The panels illustrate three learning formulations rather than three separate stages of our inference pipeline.}
    \label{fig:judgejepa_paradigms}
\end{figure*}

Such evaluation becomes particularly useful when a predictor can entertain more than one future. Conditional flow matching provides a flexible mechanism for generating diverse hypotheses by transporting independently sampled initial noise through a learned dynamics field~\cite{lipman2023flowmatching}; flow-based latent world modeling has also been explored in recent work~\cite{huo2026flowjepa}. Multiple candidates expose differences in contact events, trajectories, and goal-directed behavior that a single regressed target cannot readily reveal. Crucially, their value extends beyond representing uncertainty: when the outcomes of alternative hypotheses can be inspected, their relative quality becomes a source of supervision. Figure~\ref{fig:judgejepa_paradigms} illustrates this progression, from latent agreement, to diverse future hypotheses, to learning from judgments of their observable consequences.

Multimodal large language models (MLLMs) provide a natural interface for judging these outcomes. Given trajectory visualizations or rendered environment rollouts, they can assess whether predicted contacts, object motion, and action consequences are physically plausible and relevant to the intended task. Recent work has brought vision--language reasoning into latent world modeling through semantic guidance~\cite{zhang2026thinkjepa}, and has used visual assessments of imagined rollouts to improve robotic policies~\cite{sharma2026worldgymnast}. We instead make the \emph{predictions themselves} the object of judgment and the subsequent target of learning. This introduces a central optimization challenge: semantic judgments are evaluative rather than direct regression targets, and their absolute scores can vary with scene context or disagree with geometric evidence. Comparing candidates under a shared context offers a principled way to extract their relative quality, while geometric measurements provide task-grounded evidence for calibrating the feedback. Importantly, even unsuccessful hypotheses become informative through the contrasts they create with stronger alternatives.

Motivated by this insight, we introduce \textbf{JudgeJEPA}, an \emph{outcome-aware latent world modeling} framework that closes the loop between predicting, judging, and improving future outcomes. A JEPA predictor first estimates future visual representations, which condition a trajectory decoder based on flow matching. Independent noise seeds yield $K$ diverse action-trajectory hypotheses; each hypothesis is rendered into interpretable visual evidence or evaluated through its resulting rollout. An MLLM reviews physical plausibility and task relevance, while geometric feedback measures outcome consistency. We then introduce \textbf{JudgeGRFO} (\emph{Group-Relative Feedback Optimization}), which fuses these assessments into within-group quality weights and uses them to guide \emph{reward-weighted conditional flow matching}. Higher-quality candidates receive greater learning emphasis, and lower-quality hypotheses sharpen the comparison that determines this emphasis. Because the flow-matching decoder is conditioned on JEPA-predicted tokens, outcome-level feedback also shapes the latent predictive pathway, alongside its future-representation supervision. JudgeJEPA thus turns diverse predictions into a mechanism for \emph{outcome-guided refinement} of the predictive model, rather than treating uncertainty generation and downstream judgment as separate processes.

We evaluate JudgeJEPA on four complementary benchmarks: EgoDex for egocentric hand-trajectory forecasting~\cite{hoque2025egodex}, Physion for physical outcome prediction~\cite{bear2021physion}, and Maze and MazeR for visual planning under goal-conditioned dynamics~\cite{zhou2025dinowm}. Across these settings, JudgeJEPA achieves state-of-the-art or competitive results, supporting the effectiveness of outcome-aware predictive learning across distinct forms of physical interaction. Our contributions are fourfold:
\begin{itemize}
    \item \textbf{Outcome-aware latent world modeling.} We identify the uniform supervision problem in common latent-matching objectives and propose \textbf{JudgeJEPA}, which judges the observable consequences of diverse predicted trajectories to emphasize task-relevant physical interactions.
    \item \textbf{Group-relative feedback optimization.} We develop \textbf{JudgeGRFO}, which combines MLLM-based semantic judgment and geometric feedback into relative quality weights for conditional flow matching, allowing both successful and unsuccessful hypotheses to inform predictive refinement through their comparisons.
    \item \textbf{Selective feedback learning.} We introduce a group-level feedback rejection mechanism that selectively admits informative and outcome-consistent judgments for predictive refinement. By abstaining from updates driven by conflicting or uninformative comparisons, JudgeJEPA promotes reliable feedback-driven learning across diverse physical prediction and planning tasks.
    \item \textbf{Cross-task validation.} Experiments on EgoDex, Physion, Maze, and MazeR demonstrate the broad utility of connecting interpretable outcome evaluation to latent predictive learning across trajectory forecasting, physical reasoning, and planning.
\end{itemize}


\section{Related Work}
\label{sec:related_work}

\subsection{JEPA World Models}
Predictive representation learning offers a scalable alternative to pixel-level reconstruction by modeling the predictable structure of visual observations. I-JEPA introduced joint-embedding prediction for images~\cite{assran2023ijepa}, and V-JEPA extended this principle to spatiotemporal video representations~\cite{bardes2024vjepa}. V-JEPA~2 subsequently demonstrated the value of large-scale video pretraining for physical understanding and robot planning~\cite{assran2025vjepa2}, while V-JEPA~2.1 strengthened dense spatiotemporal features~\cite{murlabadia2026vjepa21}. Building on pretrained visual representations, DINO-WM supports planning through latent dynamics~\cite{zhou2025dinowm}, and LeWorldModel studies stable end-to-end predictive learning~\cite{maes2026lewm}. Together, these advances establish latent prediction as a promising substrate for physical intelligence. Yet the information retained by a representation and the criterion used to train its dynamics are distinct: aggregated feature-prediction losses measure embedding agreement, whereas errors at sparse contact events or task transitions may have disproportionate effects on outcomes. This distinction leaves open how predictive objectives can account for the physical significance of their errors.

\subsection{GRPO and Post-Training}
Preference-based post-training shifts learning from reproducing individual targets toward favoring better outputs. Direct Preference Optimization learns from preferred and dispreferred responses~\cite{rafailov2023dpo}, while Group Relative Policy Optimization (GRPO) estimates relative advantages from multiple samples under a shared prompt~\cite{shao2024deepseekmath}. For continuous generators, Flow-GRPO studies policy updates through stochastic flow transitions~\cite{liu2025flowgrpo}, and Neighbor GRPO develops contrastive optimization for ODE-based sampling~\cite{he2026neighborgrpo}. In parallel, reward-weighted regression and advantage-weighted regression connect preference-driven improvement to weighted supervised objectives~\cite{peters2007rwr,peng2019awr}. This line has been extended to flow generators through online reward-weighted conditional flow matching with Wasserstein regularization~\cite{fan2025orwcfm} and reward-weighted training of robotic flow policies~\cite{pfrommer2025rwfm}. These methods clarify how reward information can redirect a generative distribution. An equally consequential question arises when the reward is inferred from imagined physical outcomes: candidate comparisons may be uninformative, and perceptual judgments may conflict with directly measurable task quality. Consequently, the reliability and admissibility of feedback become as important as the mechanism that converts it into an update.

\subsection{Flow Matching}
Flow-based generation draws on two closely related traditions. Diffusion probabilistic models progressively learn to reverse a noise-corruption process~\cite{sohldickstein2015diffusion,ho2020ddpm}, while score-based stochastic differential equations provide a continuous-time account of diffusion and its associated probability-flow ODE~\cite{song2021scorebased}. Continuous normalizing flows instead parameterize distribution transport through neural ODE dynamics~\cite{chen2018neuralode}. Flow Matching unifies these perspectives at the level of probability paths, training continuous flows by regressing conditional velocity fields without simulating the generative ODE during training; its formulation encompasses diffusion paths as well as optimal-transport-inspired alternatives~\cite{lipman2023flowmatching}. Multimodal action generation has since been explored with Diffusion Policy~\cite{chi2023diffusionpolicy} and flow-based vision--language--action models such as $\pi_0$~\cite{black2025pi0}. In world modeling, Flow-JEPA extends flow-based generation to stochastic future latent trajectories~\cite{huo2026flowjepa}. Together, these developments enable rich sets of possible motions and futures, but distributional expressiveness does not itself identify which sampled outcomes preserve valid contacts, causal interactions, or goal progress. This creates an important distinction between \emph{generating alternatives} and \emph{learning from their physical consequences}.

\subsection{Multimodal Large Language Models}
Multimodal large language models (MLLMs) integrate visual perception with language reasoning, enabling image- and video-grounded descriptions, localization, and task-oriented interpretation. Early systems such as Flamingo established flexible visual--language prompting~\cite{alayrac2022flamingo}; subsequent model families, including Qwen-VL, Qwen2.5-VL, Qwen3-VL, and DeepSeek-VL2, expanded visual grounding, fine-grained perception, and multimodal reasoning~\cite{bai2023qwenvl,bai2025qwen25vl,bai2025qwen3vl,wu2024deepseekvl2}. These capabilities have motivated the use of visual-language feedback beyond recognition: VideoScore studies automated evaluation of generated video~\cite{he2024videoscore}, ThinkJEPA uses vision--language reasoning to guide latent prediction~\cite{zhang2026thinkjepa}, and World-Gymnast exploits VLM assessments of imagined rollouts for robotic policy learning~\cite{sharma2026worldgymnast}. Yet semantic competence does not automatically yield calibrated physical evaluation. MLLM-as-a-Judge reports discrepancies between absolute scoring, pairwise comparison, and batch ranking~\cite{chen2024mllmjudge}; PhysBench documents weaknesses in physical reasoning~\cite{chow2025physbench}, while perceptual-bias analyses show that plausible textual judgments can diverge from visual evidence~\cite{park2026perceptualbias}. These findings point to a broader challenge for feedback-driven physical learning: semantic assessments should add information about interactions and events beyond measurable geometric quantities, while uncertain or non-discriminative comparisons require careful treatment before they influence training.


\section{Preliminaries}
\label{sec:preliminaries}

\noindent\textbf{Predictive representations.}
Let $X_t=(o_{t-L+1},\ldots,o_t)$ denote an observed video
context and $X_t^+=(o_{t+1},\ldots,o_{t+H})$ its future segment.
A visual encoder $E$ maps the context to $Z_t=E(X_t)$,
and a latent predictor $P_\theta$ estimates the representation
of the future segment. In the joint-embedding predictive
framework~\cite{assran2023ijepa,assran2025vjepa2}, learning
aligns predicted features with encoded future observations:
\begin{equation}
\label{eq:prelim_latent}
\begin{aligned}
\widehat Z_t^+ &= P_\theta(Z_t),\qquad
Z_t^+ = \operatorname{sg}\!\left(E(X_t^+)\right),\\[-1pt]
\mathcal L_{\mathrm{lat}}
&= \frac{1}{N}\sum_{j=1}^{N}
d_{\mathrm{lat}}\!\left(\widehat z_j^+,z_j^+\right),
\end{aligned}
\end{equation}
where $N$ is the number of predicted tokens,
$d_{\mathrm{lat}}$ is the representation-space discrepancy,
and $\operatorname{sg}$ denotes stop-gradient. We use a frozen
visual encoder and train the predictor on future latent targets.
This establishes a shared visual prediction interface across
the downstream tasks considered in this work.

\noindent\textbf{Conditional flow matching.}
Flow matching~\cite{lipman2023flowmatching} learns a
time-dependent velocity field that transports a simple
source distribution to a target distribution. Given a
conditioning variable $c$, a target trajectory $y$, and
$\epsilon\sim\mathcal N(0,I)$, the linear conditional path
and its target velocity are
\begin{equation}
\label{eq:prelim_cfm_path}
x_s=(1-s)\epsilon+sy,\qquad
u_s=y-\epsilon,\qquad s\sim\mathcal U(0,1).
\end{equation}
The velocity model $v_\phi$ is trained by conditional
regression,
\begin{equation}
\label{eq:prelim_cfm}
\mathcal L_{\mathrm{CFM}}
=\mathbb E_{y,\epsilon,s}
\bigl[\|v_\phi(x_s,s,c)-u_s\|_2^2\bigr].
\end{equation}
The learned field defines an ordinary differential equation
$\mathrm d x_s/\mathrm d s=v_\phi(x_s,s,c)$ for generating
samples from an initial noise draw. In JudgeJEPA, this
conditional transport provides the foundation for expressing
alternative motion hypotheses from predicted visual features.


\section{Method}
\label{sec:method}

\subsection{Overview: Outcome-Aware Predictive Learning}
\label{sec:method_overview}

\begin{figure*}[!t]
  \centering
  \includegraphics[width=\textwidth]{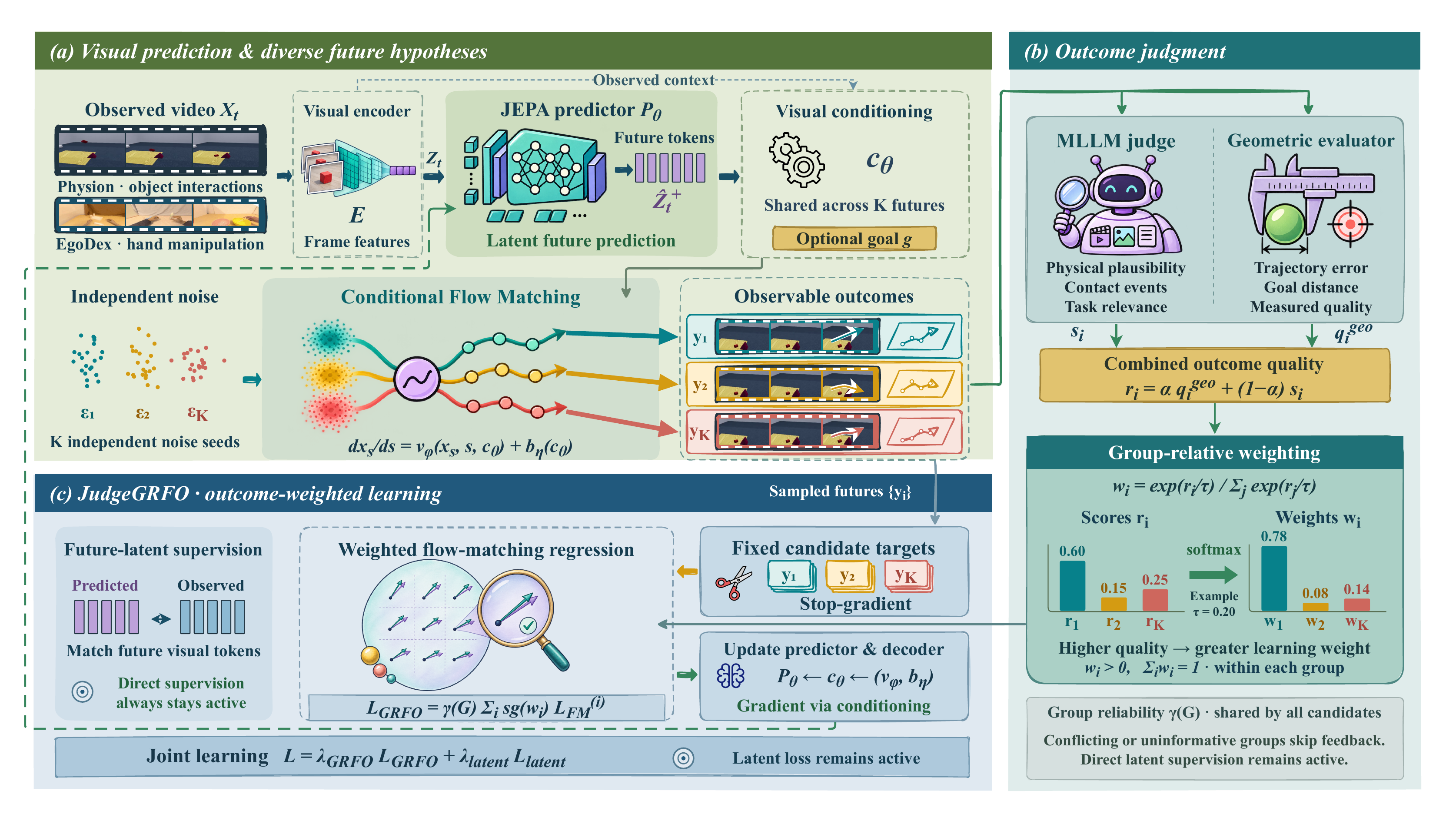}
  \caption{\textbf{Overview of JudgeJEPA.}
  JEPA-predicted visual features condition diverse trajectory
  hypotheses. Observable consequences are evaluated through
  complementary multimodal and geometric judgments; selective
  group-relative weights guide reward-weighted flow matching
  and refine the predictive representation.}
  \label{fig:method_overview}
\end{figure*}

JudgeJEPA connects representation prediction to the
physical consequences of alternative futures. A JEPA
predictor first estimates future visual tokens; a conditional
flow decoder generates diverse motion hypotheses from
those tokens; and an outcome evaluator compares their
observable consequences. Selective group-relative feedback
then refines the flow decoder and, through its conditioning,
the visual predictor.
The overall training architecture is illustrated in
Fig.~\ref{fig:method_overview}.

Using the notation of Sec.~\ref{sec:preliminaries}, we form
the common generative context
\begin{equation}
\label{eq:method_context}
c_\theta=C\!\left(Z_t,\widehat Z_t^+,g\right),
\end{equation}
where $C$ is a conditioning interface and $g$ is optional
task or goal information. The predictor $P_\theta$ performs
action-free future representation prediction; candidate
motions enter through the subsequent flow decoder. The
same formulation accommodates trajectory forecasting,
contact reasoning, and visual-goal planning through their
respective observable outcome interfaces.

\subsection{Diverse Futures and Observable Outcomes}
\label{sec:method_outcomes}

For a shared context $c_\theta$, we draw $K$ independent
noise seeds $\epsilon_i\sim\mathcal N(0,I)$ and integrate
the conditional flow
\begin{equation}
\label{eq:method_sampling}
\begin{aligned}
\frac{\mathrm d x_s^{(i)}}{\mathrm d s}
&=v_\phi\!\left(x_s^{(i)},s,c_\theta\right)
+b_\eta(c_\theta),\\
x_0^{(i)}&=\epsilon_i,\qquad y_i=x_1^{(i)}.
\end{aligned}
\end{equation}
Here $b_\eta$ is a context-dependent locator bias and
$v_\phi$ is the learned velocity field. We use deterministic
Euler integration for each sampled seed. Thus,
$\mathcal Y=\{y_i\}_{i=1}^{K}$ represents distinct futures
under identical visual conditioning, with variation induced
by the independent initial seeds.

An outcome interface $\mathcal R$ maps each hypothesis to
evidence that can be inspected in the original task space:
\begin{equation}
\label{eq:method_observable}
\omega_i=\mathcal R(X_t,y_i,g).
\end{equation}
Depending on the benchmark, $\omega_i$ comprises a
visualized 3D trajectory, a rendered physical evolution,
or an environment rollout. It exposes interactions,
collisions, spatial progress, and goal relations in a common
format. When observed future frames $X_t^+$ are available
during training, their aligned visual evidence $\omega^+$
is also provided as a reference for judging candidate
consequences. Future observations are used for supervision
and outcome review, while generation remains conditioned
on the observed context $X_t$.

\subsection{Group-Relative Semantic and Geometric Judgment}
\label{sec:method_judgment}

We assess each candidate using complementary evidence.
A multimodal reviewer $M$ evaluates interaction semantics
and event consistency, while a geometric evaluator $G$
quantifies measurable outcome quality:
\begin{equation}
\label{eq:method_reward}
\begin{aligned}
s_i &= M(\omega_i,\omega^+,g),\qquad
q_i^{\mathrm{geo}}=G(\omega_i,\omega^+,g),\\
r_i &= \alpha q_i^{\mathrm{geo}}+(1-\alpha)s_i.
\end{aligned}
\end{equation}
The optional reference $\omega^+$ is omitted for tasks
whose evaluable evidence is defined directly by the goal
or environment. We orient and normalize both components
so that larger values indicate higher quality and their
scales are comparable. The coefficient $\alpha$ determines
the relative contribution of geometric and semantic
evidence.

Rather than interpreting the mixed quality $r_i$ as an
absolute reward across unrelated scenes, JudgeJEPA uses
its within-context differences to obtain
\begin{equation}
\label{eq:method_weights}
w_i=\frac{\exp(r_i/\tau)}
{\sum_{j=1}^{K}\exp(r_j/\tau)},\qquad
\sum_{i=1}^{K}w_i=1,
\end{equation}
where $\tau$ controls the concentration of learning weight
on relatively stronger outcomes. All candidates share the
same context and task objective, so group comparison
highlights the physical and semantic distinctions that
matter for that prediction.

\subsection{JudgeGRFO: Selective Group-Relative Feedback Optimization}
\label{sec:method_grfo}

The feedback is admitted when a group provides a
meaningful quality contrast supported by geometric and
semantic evidence. Let $e_i$ be a geometric outcome error
(smaller is better), and define the set of geometrically
distinguishable pairs as
$\mathcal P_G=\{(i,j):|e_i-e_j|>\delta_{\mathrm{geo}}\}$.
A semantic--geometric ordering conflict is indicated by
\begin{equation}
\label{eq:method_conflict}
B(\mathcal G)=\mathbf 1\!\left[
\exists(i,j)\in\mathcal P_G:\,
(s_i-s_j)(e_i-e_j)>0\right].
\end{equation}
With $\Delta(\mathcal G)=\max_i r_i-\min_i r_i$,
the group-admission gate is
\begin{equation}
\label{eq:method_gate}
\gamma(\mathcal G)=
\bigl(1-B(\mathcal G)\bigr)
\mathbf 1\!\left[\Delta(\mathcal G)>\delta_r\right].
\end{equation}
This criterion admits groups that contain informative
comparisons and maintain consistency with clearly
measurable outcome differences.

For each admitted candidate, we treat the sampled endpoint
$\bar y_i=\operatorname{sg}(y_i)$ as a fixed target, resample
$\epsilon_i'\sim\mathcal N(0,I)$ independently, and draw
$s\sim\mathcal U(s_{\min},s_{\max})$. Following the
conditional path in Eq.~\ref{eq:prelim_cfm_path}, we set
\begin{equation}
\label{eq:method_regression_path}
\widetilde x_s^{(i)}=(1-s)\epsilon_i'+s\bar y_i,
\qquad u_i=\bar y_i-\epsilon_i'.
\end{equation}
The candidate-level velocity regression is
\begin{equation}
\label{eq:method_fm_loss}
\mathcal L_{\mathrm{FM}}^{(i)}=
\mathbb E_{s,\epsilon_i'}\!\left[
\left\|v_\phi(\widetilde x_s^{(i)},s,c_\theta)
+b_\eta(c_\theta)-u_i\right\|_2^2\right].
\end{equation}
Our \emph{Group-Relative Feedback Optimization}
(JudgeGRFO) uses the admitted, group-normalized preferences
to weight this regression:
\begin{equation}
\label{eq:method_grfo_loss}
\mathcal L_{\mathrm{GRFO}}=
\gamma(\mathcal G)\sum_{i=1}^{K}
\operatorname{sg}(w_i)\,
\mathcal L_{\mathrm{FM}}^{(i)}.
\end{equation}
The generated endpoints and judgment weights serve as
fixed supervision within each update. Gradients through
the fresh velocity evaluation and its context $c_\theta$
jointly optimize the flow decoder, locator, and JEPA
predictor. We retain representation prediction alongside
outcome-weighted refinement:
\begin{equation}
\label{eq:method_total_loss}
\mathcal L=\lambda_{\mathrm{lat}}\mathcal L_{\mathrm{lat}}
+\lambda_{\mathrm{GRFO}}\mathcal L_{\mathrm{GRFO}}.
\end{equation}
The frozen encoder supplies stable future targets, while
the admitted comparisons provide complementary
outcome-level learning signals.

\subsection{Inference and Task Adaptation}
\label{sec:method_inference}

The trained predictor provides a common visual forecast
to task-specific readouts. For direct trajectory forecasting,
a task-specific readout returns the nominal predicted
trajectory. For planning, flow-conditioned proposals can
be integrated into the task's standard model-predictive
planning procedure. Multimodal review, reference-future
comparison, and group-admission decisions operate during training.
This preserves the predictive interface while transferring
outcome-aware learning across the four benchmarks.


\providecommand{\expGood}[1]{\textsuperscript{{\color{green!50!black}\fontsize{5.4}{6}\selectfont #1}}}
\providecommand{\expBad}[1]{\textsuperscript{{\color{red!75!black}\fontsize{5.4}{6}\selectfont #1}}}

\section{Experiments}
\label{sec:experiments}

We evaluate JudgeJEPA on four benchmarks spanning trajectory forecasting,
physical-event reasoning, and visual planning. The experiments examine
three aspects of outcome-aware predictive learning: its effectiveness
across tasks, the roles of complementary feedback signals, and the value
of comparing diverse candidate futures.

\subsection{Experimental Setup}
\label{sec:exp_setup}

\noindent\textbf{Benchmarks and metrics.}
\textbf{EgoDex}~\cite{hoque2025egodex} evaluates 3D hand-trajectory
forecasting from egocentric observations. We report average displacement
error (ADE), final displacement error (FDE), and joint accuracy within
$5\,$cm (Acc.), following~\cite{zhang2026thinkjepa}. Both errors are
measured in meters.
\textbf{Physion}~\cite{bear2021physion} probes the prediction of physical
interactions through contact classification; we report accuracy and
ROC-AUC.
\textbf{Maze} and \textbf{MazeR} form an in-distribution/out-of-distribution
pair for visual-goal planning~\cite{wen2026slotjepa}.
Maze uses the standard obstacle configuration, whereas MazeR randomizes
obstacle layouts and evaluates on layouts unseen during training. The
agent must therefore infer feasible routes from the current visual
observation and goal despite changes in obstacle geometry. We report
success rate and mean final goal distance for both settings. MazeR
specifically probes whether outcome-aware dynamics transfer beyond the
spatial configurations encountered during training.

\noindent\textbf{Implementation and comparison.}
To ensure backbone-aligned comparisons with representative methods,
we follow the V-JEPA~2 setting for EgoDex and
Physion~\cite{zhang2026thinkjepa} and the V-JEPA~2.1 setting for
Maze/MazeR~\cite{wen2026slotjepa}; our controlled variants share
the same backbone within each benchmark. In all cases, the JEPA
predictor receives visual
context without candidate actions. Its predicted tokens condition the
flow decoder, which transports independent noise seeds through a
deterministic Euler-integrated ODE ($K=4$ for Maze/MazeR). During training, the
MLLM reviews visualized or executed candidate outcomes alongside
geometric feedback. We use a geometric/semantic reward mixture of
$0.25/0.75$ and group-softmax temperature $\tau=0.25$. Selectively
admitted groups train the decoder by reward-weighted flow matching,
whose conditioning gradient also refines the predictor; latent
prediction supervision remains active. The MLLM is absent at inference.
For controlled comparisons, we evaluate the V-JEPA predictor, its
flow-matching extension, a ThinkJEPA implementation, and an SDE-based
ratio-GRPO feedback optimizer under our setting. Other published
methods are marked as literature references rather than treated as
matched reruns.

\noindent\textbf{Compute and reviewer.}
Training used one NVIDIA H200 GPU; approximate flow warm-up/feedback
fine-tuning times were $2.3/5.1\,$h (Maze), $0.25/6.2\,$h (MazeR),
and $0.5/1.0\,$h (Physion). Physion contact-head fitting added
$\sim\!1.2\,$h. Multimodal outcome judgments used the
DeepSeek-V4.1-Flash-1017 API.

\subsection{Main Results}
\label{sec:exp_main}

\noindent\emph{Superscripts show absolute changes from V-JEPA + FM
(green: improvement; red: degradation; \%: percentage points).}

\begin{table}[!tbp]
  \centering
  \caption{\textbf{EgoDex hand-trajectory forecasting.}
  ADE/FDE in meters; joint Acc. in \%.
  Published BC/DDPM/FM and VLM-only values follow~\cite{zhang2026thinkjepa}.}
  \label{tab:exp_egodex}
  \small
  \setlength{\tabcolsep}{2pt}
  \begin{tabular*}{\columnwidth}{@{\extracolsep{\fill}}lccc@{}}
    \toprule
    Method & ADE $\downarrow$ & FDE $\downarrow$ & Acc. $\uparrow$ \\
    \midrule
    \multicolumn{4}{@{}l}{\emph{Published trajectory references}} \\
    Decoder-only + BC   & 0.0767 & 0.0818 & -- \\
    Decoder-only + DDPM & 0.1148 & 0.1238 & -- \\
    Decoder-only + FM   & 0.1527 & 0.1574 & -- \\
    Encoder--decoder + BC   & 0.0774 & 0.0924 & -- \\
    Encoder--decoder + DDPM & 0.1272 & 0.1245 & -- \\
    Encoder--decoder + FM   & 0.1736 & 0.1557 & -- \\
    \midrule
    \multicolumn{4}{@{}l}{\emph{Visual-world-model and semantic references}} \\
    Qwen3-VL (VLM-only) & 0.1420 & 0.1440 & 8.40 \\
    V-JEPA 2 predictor  & 0.0710 & 0.0660 & 47.10 \\
    V-JEPA 2 + FM       & 0.0719 & 0.1013 & 38.24 \\
    ThinkJEPA~\cite{zhang2026thinkjepa}
                         & 0.0610 & \textbf{0.0560} & 59.60 \\
    \midrule
    SDE + ratio-based GRPO
      & 0.0643\expGood{-0.0076} & 0.0856\expGood{-0.0157}
      & 45.73\expGood{+7.49\%} \\
    \textbf{JudgeJEPA}
      & \textbf{0.0553}\expGood{-0.0166} & 0.0801\expGood{-0.0212}
      & \textbf{59.75}\expGood{+21.51\%} \\
    \bottomrule
  \end{tabular*}
\end{table}

\begin{table}[!tbp]
  \centering
  \caption{\textbf{Physion contact prediction.}
  Contact-classification accuracy (\%) and ROC-AUC.}
  \label{tab:exp_physion}
  \small
  \setlength{\tabcolsep}{6pt}
  \begin{tabular*}{\columnwidth}{@{\extracolsep{\fill}}lcc@{}}
    \toprule
    Method & Acc. (\%) $\uparrow$ & ROC-AUC $\uparrow$ \\
    \midrule
    DINO-WM~\cite{zhou2025dinowm} & 64.80 & 0.705 \\
    V-JEPA 2 (observed-only) & 73.80 & 0.820 \\
    V-JEPA 2 predictor & 74.10 & 0.821 \\
    V-JEPA 2 + FM      & 73.92 & 0.818 \\
    ThinkJEPA~\cite{zhang2026thinkjepa} & 75.40 & 0.828 \\
    \midrule
    SDE + ratio-based GRPO
      & 78.08\expGood{+4.16\%} & 0.853\expGood{+0.035} \\
    \textbf{JudgeJEPA}
      & \textbf{79.67}\expGood{+5.75\%}
      & \textbf{0.866}\expGood{+0.048} \\
    \bottomrule
  \end{tabular*}
\end{table}

\begin{table}[!tbp]
  \centering
  \caption{\textbf{Maze/MazeR visual planning.}
  $S$: success (\%); $D$: mean final goal distance.
  Published references follow Slot-JEPA (arXiv v1)~\cite{wen2026slotjepa}
  and use its evaluation protocol.}
  \label{tab:exp_planning}
  \footnotesize
  \setlength{\tabcolsep}{2pt}
  \begin{tabular*}{\columnwidth}{@{\extracolsep{\fill}}lcccc@{}}
    \toprule
    & \multicolumn{2}{c}{Maze} & \multicolumn{2}{c}{MazeR} \\
    \cmidrule(lr){2-3}\cmidrule(l){4-5}
    \raisebox{8pt}[0pt][0pt]{Method}
      & $S\uparrow$ & $D\downarrow$ & $S\uparrow$ & $D\downarrow$ \\
    \midrule
    \multicolumn{5}{@{}l}{\emph{Our evaluation}} \\
    V-JEPA 2.1 predictor & 92 & 0.382 & 86 & 0.541 \\
    V-JEPA 2.1 + FM      & 84 & 0.405 & 84 & 0.727 \\
    ThinkJEPA             & 94 & 0.434 & 92 & 0.532 \\
    \midrule
    SDE + ratio-based GRPO
      & 96\expGood{+12\%} & 0.424\expBad{+0.019}
      & \textbf{96}\expGood{+12\%} & 0.464\expGood{-0.263} \\
    \textbf{JudgeJEPA}
      & \textbf{100}\expGood{+16\%} & \textbf{0.373}\expGood{-0.032}
      & \textbf{96}\expGood{+12\%} & \textbf{0.461}\expGood{-0.266} \\
    \midrule
    \multicolumn{5}{@{}l}{\emph{Published visual-goal references}} \\
    DINO-CLS~\cite{caron2021dino} & 88 & -- & 70 & -- \\
    ResNet~\cite{he2016resnet} & 98 & -- & 68 & -- \\
    R3M~\cite{nair2023r3m} & \textbf{100} & -- & 32 & -- \\
    DINO-WM~\cite{zhou2025dinowm} & \textbf{100} & -- & 86 & -- \\
    LeWM~\cite{maes2026lewm}       & 98 & -- & 88 & -- \\
    Slot-JEPA~\cite{wen2026slotjepa}
      & \textbf{100} & -- & \textbf{96} & -- \\
    \bottomrule
  \end{tabular*}
\end{table}

\noindent\textbf{Trajectory accuracy and physical reasoning.}
On EgoDex (Tab.~\ref{tab:exp_egodex}), JudgeJEPA reduces ADE from
$0.0719$ to $0.0553\,$m relative to V-JEPA 2 + FM, while
joint accuracy rises from $38.24\%$ to $59.75\%$. Relative to
ThinkJEPA, it further reduces ADE by $9.3\%$; ThinkJEPA achieves the
lowest FDE. On Physion (Tab.~\ref{tab:exp_physion}), JudgeJEPA
reaches $79.67\%$ accuracy and $0.866$ ROC-AUC, improving on the
V-JEPA 2 + FM baseline by $5.75$ percentage points and $0.048$ ROC-AUC.
These results connect outcome-aware feedback to both fine-grained
motion fidelity and discrimination of physical interactions.

\noindent\textbf{Visual planning and generalization to unseen layouts.}
On Maze and MazeR (Tab.~\ref{tab:exp_planning}), JudgeJEPA attains
$100\%$ and $96\%$ success, gains of $16$ and $12$ percentage points
over the V-JEPA 2.1 + FM baselines, with final distances of $0.373$
and $0.461$. MazeR evaluates randomized obstacle layouts unseen during
training, requiring feasible-route inference beyond familiar spatial
configurations. On this benchmark, JudgeJEPA raises success from
$84\%$ to $96\%$ and reduces final distance from $0.727$ to $0.461$
(an absolute reduction of $0.266$). Its high success under layout
changes supports the transfer of outcome-aware predictive dynamics
to unseen routes. Published references provide additional context.

\noindent\textbf{Comparison with ratio-based feedback optimization.}
We further compare JudgeJEPA with an MLLM-guided SDE-based
GRPO variant following Flow-GRPO~\cite{liu2025flowgrpo}.
While SDE-based GRPO optimizes stochastic transitions through
policy likelihood ratios, JudgeJEPA translates group-relative
preferences directly into weighted velocity-field supervision.
This distinction is particularly relevant to latent world modeling,
where trajectory-level judgments must inform the learning of
temporally consistent dynamics.
As also discussed in Neighbor GRPO~\cite{he2026neighborgrpo},
distributing outcome-level feedback across stochastic transitions
can lead to inefficient credit assignment.
Our formulation instead provides direct flow-matching targets
for preferred futures, jointly regularized by latent prediction
supervision, enabling more effective feedback integration.
Consistent with this interpretation, JudgeJEPA improves joint
accuracy on EgoDex from $45.73\%$ to $59.75\%$
(Tab.~\ref{tab:exp_egodex}), accuracy on Physion from
$78.08\%$ to $79.67\%$ (Tab.~\ref{tab:exp_physion}),
and success rate on Maze from $96\%$ to $100\%$
(Tab.~\ref{tab:exp_planning}).
On MazeR (Tab.~\ref{tab:exp_planning}), both methods achieve
$96\%$ success, while JudgeJEPA obtains a slightly lower
terminal distance ($0.461$ vs.\ $0.464$).

\FloatBarrier

\subsection{Ablation Studies}
\label{sec:exp_ablation}

\begin{table}[!tbp]
  \centering
  \caption{\textbf{Task-wise analysis of feedback components.}
  All four benchmarks compare semantic and geometric evidence,
  selective group admission, flow-decoder-only updates,
  and the full predictive learning pipeline.}
  \label{tab:exp_ablation}
  \small
  \setlength{\tabcolsep}{4.0pt}
  \begin{tabular*}{\columnwidth}{@{\extracolsep{\fill}}lccc@{}}
    \toprule
    \multicolumn{4}{@{}l}{\emph{EgoDex: trajectory prediction and optimization}} \\
    Variant & ADE $\downarrow$ & FDE $\downarrow$ & Acc. $\uparrow$ \\
    \midrule
    Semantic only      & 0.0590 & 0.0847 & 51.08 \\
    Geometry only      & 0.0601 & 0.0839 & 44.59 \\
    w/o selective admission & 0.0610 & 0.0880 & 50.41 \\
    Flow-only update   & 0.0589 & 0.0821 & 52.16 \\
    \textbf{Full model} & \textbf{0.0553}
                        & \textbf{0.0801} & \textbf{59.75} \\
    \bottomrule
  \end{tabular*}

  \vspace{3pt}
  \setlength{\tabcolsep}{6.0pt}
  \begin{tabular*}{\columnwidth}{@{\extracolsep{\fill}}lcc@{}}
    \multicolumn{3}{@{}l}{\emph{Physion: physical contact prediction}} \\
    Variant & Acc. (\%) $\uparrow$ & ROC-AUC $\uparrow$ \\
    \midrule
    Semantic only      & 77.93 & 0.842 \\
    Geometry only      & 76.24 & 0.833 \\
    w/o selective admission & 79.21 & 0.862 \\
    Flow-only update   & 79.15 & 0.860 \\
    \textbf{Full model} & \textbf{79.67} & \textbf{0.866} \\
    \bottomrule
  \end{tabular*}

  \vspace{3pt}
  \setlength{\tabcolsep}{3.2pt}
  \begin{tabular*}{\columnwidth}{@{\extracolsep{\fill}}lcccc@{}}
    \multicolumn{5}{@{}l}{\emph{Maze/MazeR: visual-goal planning}} \\
    & \multicolumn{2}{c}{Maze} & \multicolumn{2}{c}{MazeR} \\
    \cmidrule(lr){2-3}\cmidrule(l){4-5}
    \raisebox{8pt}[0pt][0pt]{Variant}
      & $S\uparrow$ & $D\downarrow$ & $S\uparrow$ & $D\downarrow$ \\
    \midrule
    Semantic only & 92 & \textbf{0.369} & 90 & 0.580 \\
    Geometry only & 88 & 0.384 & 88 & 0.632 \\
    w/o selective admission & 96 & 0.400 & 94 & 0.475 \\
    Flow-only update & 96 & 0.423 & 94 & 0.476 \\
    \textbf{Full model} & \textbf{100} & 0.373
                        & \textbf{96} & \textbf{0.461} \\
    \bottomrule
  \end{tabular*}
\end{table}

\noindent\textbf{Complementary outcome evidence.}
Across all four benchmarks, combining the two feedback sources yields
the strongest planning success rates and joint performance
(Tab.~\ref{tab:exp_ablation}). For example, MazeR success increases
from $90\%$ with semantic-only feedback and $88\%$ with
geometry-only feedback to $96\%$ with their combination. On Physion,
joint feedback achieves $0.866$ ROC-AUC, compared with $0.842$ and
$0.833$. This supports a complementary assessment of measurable
geometric progress and interaction-level semantics.

\noindent\textbf{Selective admission of informative groups.}
Disabling group admission while retaining the relative weights lowers
EgoDex joint accuracy from $59.75\%$ to $50.41\%$ and raises ADE
from $0.0553$ to $0.0610\,$m. Maze/MazeR success drops from
$100\%$/$96\%$ to $96\%$/$94\%$, and Physion ROC-AUC from
$0.866$ to $0.862$. The gains from selective admission are
consistent with filtering low-contrast groups and semantic--geometric
ranking conflicts, concentrating flow-matching updates on more
reliable outcome distinctions.

\noindent\textbf{Refining the predictor through flow feedback.}
When feedback updates only the flow decoder, EgoDex joint accuracy
reaches $52.16\%$; updating the predictor through flow conditioning
raises it to $59.75\%$ and reduces ADE from $0.0589$ to $0.0553\,$m.
Updating the predictor also raises Physion accuracy from $79.15\%$ to
$79.67\%$, Maze success from $96\%$ to $100\%$, and MazeR success
from $94\%$ to $96\%$. These controlled comparisons show how
group-relative flow feedback transfers outcome quality into the
underlying latent predictor.

\FloatBarrier

\subsection{Sensitivity to Candidate Group Size}
\label{sec:exp_k}

\noindent\textbf{Benefit of comparative diversity.}
Figure~\ref{fig:exp_k} shows a consistent improvement as the candidate
group grows from $K=1$ to $K=4$. Maze success increases from $86\%$
to $100\%$, while MazeR success rises from $86\%$ to $96\%$; their
mean final distances decrease from $0.405$ to $0.373$ and from $0.545$
to $0.461$, respectively. More alternatives expose a wider range of
plausible outcomes under the same visual context, making relative
semantic and geometric judgments more informative for flow-matching
updates. The improvement on MazeR further connects candidate diversity
to learning predictive behavior transferable to unseen layouts.

\noindent\textbf{Diminishing returns beyond four candidates.}
At $K=8$, Maze maintains $100\%$ success and decreases final distance
from $0.373$ to $0.362$;
MazeR records $94\%$ success and $0.482$ final distance, compared with
$96\%$ and $0.461$ at $K=4$. This trend is consistent with diminishing
\emph{effective} diversity: as more samples occupy similar high-quality
motion modes, additional candidates can yield redundant within-group
comparisons rather than proportionally more distinct feedback.
Finite pixel resolution also limits how finely visually similar
near-goal trajectories can be distinguished. In Maze, the $0.5\,$m
success radius further saturates the binary success metric once most
plans enter the goal region, even though terminal distances can still
vary. Under MazeR's changing obstacles, the usefulness of additional
candidates depends on whether they cover genuinely different feasible
routes across layouts; increasing the nominal group size alone need not
increase this coverage. Together, the curves favor $K=4$ as a strong
balance between informative group comparisons, spatial generalization,
and candidate-generation and review cost.

\par\smallskip
\noindent\begin{minipage}{\columnwidth}
  \centering
  \includegraphics[width=\columnwidth]{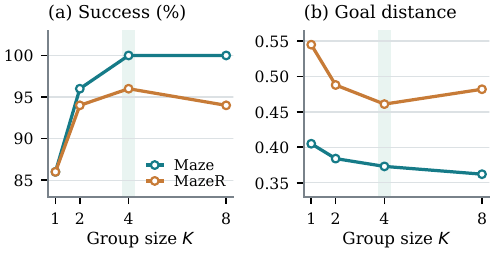}
  \captionof{figure}{\textbf{Group-size sensitivity.}
  Maze and MazeR success (left) and final goal distance (right)
  for $K\in\{1,2,4,8\}$; shading indicates $K=4$.}
  \label{fig:exp_k}
\end{minipage}
\par\smallskip

\FloatBarrier


\section{Conclusion and Future Work}
\label{sec:conclusion}

We presented \textbf{JudgeJEPA}, an outcome-aware
framework for learning latent world models from diverse
future hypotheses and group-relative feedback. JudgeJEPA
couples JEPA-based visual prediction with conditional flow
generation, converts imagined futures into observable
physical consequences, and evaluates their relative quality
through complementary semantic and geometric evidence.
Its selective feedback mechanism translates informative
comparisons into reward-weighted flow-matching updates,
jointly refining future generation and its latent visual
conditioning. Experiments on EgoDex, Physion, Maze, and
MazeR demonstrate the value of outcome-aware prediction
for trajectory accuracy, physical-event understanding, and
visual-goal planning.

Looking ahead, we envision extending this learning
principle to longer-horizon, contact-rich interactions and
more varied embodied environments. Adaptive review
scheduling and calibrated multimodal judgments offer
promising ways to scale feedback while preserving its
physical relevance. These directions point toward world
models that increasingly learn from the consequences of
their own predictions across tasks and environments.

{
    \small
    \bibliographystyle{ieeenat_fullname}
    \bibliography{main}

\begin{thebibliography}{39}
\providecommand{\natexlab}[1]{#1}
\providecommand{\url}[1]{\texttt{#1}}
\expandafter\ifx\csname urlstyle\endcsname\relax
  \providecommand{\doi}[1]{doi: #1}\else
  \providecommand{\doi}{doi: \begingroup \urlstyle{rm}\Url}\fi

\bibitem[Alayrac et~al.(2022)Alayrac, Donahue, Luc, Miech, Barr,
  et~al.]{alayrac2022flamingo}
Jean-Baptiste Alayrac, Jeff Donahue, Pauline Luc, Antoine Miech, Iain Barr,
  et~al.
\newblock {Flamingo: A Visual Language Model for Few-Shot Learning}.
\newblock In \emph{Advances in Neural Information Processing Systems}, 2022.

\bibitem[Assran et~al.(2023)Assran, Duval, Misra, Bojanowski, Vincent, Rabbat,
  LeCun, and Ballas]{assran2023ijepa}
Mahmoud Assran, Quentin Duval, Ishan Misra, Piotr Bojanowski, Pascal Vincent,
  Michael Rabbat, Yann LeCun, and Nicolas Ballas.
\newblock {Self-Supervised Learning from Images with a Joint-Embedding
  Predictive Architecture}.
\newblock In \emph{Proceedings of the IEEE/CVF Conference on Computer Vision
  and Pattern Recognition}, pages 15619--15629, 2023.

\bibitem[Assran et~al.(2025)Assran, Bardes, Fan, Garrido, Howes, Komeili,
  Muckley, Rizvi, Roberts, Sinha, Zholus, Arnaud, Gejji, Martin, Robert~Hogan,
  Dugas, Bojanowski, Khalidov, Labatut, Massa, Szafraniec, Krishnakumar, Li,
  Ma, Chandar, Meier, LeCun, Rabbat, and Ballas]{assran2025vjepa2}
Mahmoud Assran, Adrien Bardes, David Fan, Quentin Garrido, Russell Howes,
  Mojtaba Komeili, Matthew Muckley, Ammar Rizvi, Claire Roberts, Koustuv Sinha,
  Artem Zholus, Sergio Arnaud, Abha Gejji, Ada Martin, Francois Robert~Hogan,
  Daniel Dugas, Piotr Bojanowski, Vasil Khalidov, Patrick Labatut, Francisco
  Massa, Marc Szafraniec, Kapil Krishnakumar, Yong Li, Xiaodong Ma, Sarath
  Chandar, Franziska Meier, Yann LeCun, Michael Rabbat, and Nicolas Ballas.
\newblock {V-JEPA 2: Self-Supervised Video Models Enable Understanding,
  Prediction and Planning}, 2025.
\newblock arXiv preprint arXiv:2506.09985.

\bibitem[Bai et~al.(2023)Bai, Bai, Yang, Wang, Tan, Wang, Lin, Zhou, and
  Zhou]{bai2023qwenvl}
Jinze Bai, Shuai Bai, Shusheng Yang, Shijie Wang, Sinan Tan, Peng Wang, Junyang
  Lin, Chang Zhou, and Jingren Zhou.
\newblock {Qwen-VL: A Versatile Vision-Language Model for Understanding,
  Localization, Text Reading, and Beyond}, 2023.
\newblock arXiv preprint arXiv:2308.12966.

\bibitem[Bai et~al.(2025{\natexlab{a}})Bai, Cai, Chen, Chen, Chen, Cheng,
  et~al.]{bai2025qwen3vl}
Shuai Bai, Yuxuan Cai, Ruizhe Chen, Keqin Chen, Xionghui Chen, Zesen Cheng,
  et~al.
\newblock {Qwen3-VL Technical Report}, 2025{\natexlab{a}}.
\newblock arXiv preprint arXiv:2511.21631.

\bibitem[Bai et~al.(2025{\natexlab{b}})Bai, Chen, Liu, Wang, Ge, Song, Dang,
  Wang, Wang, Tang, et~al.]{bai2025qwen25vl}
Shuai Bai, Keqin Chen, Xuejing Liu, Jialin Wang, Wenbin Ge, Sibo Song, Kai
  Dang, Peng Wang, Shijie Wang, Jun Tang, et~al.
\newblock {Qwen2.5-VL Technical Report}, 2025{\natexlab{b}}.
\newblock arXiv preprint arXiv:2502.13923.

\bibitem[Bardes et~al.(2024)Bardes, Garrido, Ponce, Chen, Rabbat, LeCun,
  Assran, and Ballas]{bardes2024vjepa}
Adrien Bardes, Quentin Garrido, Jean Ponce, Xinlei Chen, Michael Rabbat, Yann
  LeCun, Mahmoud Assran, and Nicolas Ballas.
\newblock {Revisiting Feature Prediction for Learning Visual Representations
  from Video}.
\newblock \emph{Transactions on Machine Learning Research}, 2024.

\bibitem[Bear et~al.(2021)Bear, Wang, Mrowca, Binder, Tung, Pramod, Holdaway,
  Tao, Smith, Sun, Li, Kanwisher, Tenenbaum, Yamins, and Fan]{bear2021physion}
Daniel~M. Bear, Elias Wang, Damian Mrowca, Felix~J. Binder, Hsiao-Yu~Fish Tung,
  R.~T. Pramod, Cameron Holdaway, Sirui Tao, Kevin Smith, Fan-Yun Sun, Fei-Fei
  Li, Nancy Kanwisher, Joshua~B. Tenenbaum, Daniel L.~K. Yamins, and Judith~E.
  Fan.
\newblock {Physion: Evaluating Physical Prediction from Vision in Humans and
  Machines}.
\newblock In \emph{Proceedings of the Neural Information Processing Systems
  Track on Datasets and Benchmarks}, 2021.

\bibitem[Black et~al.(2025)Black, Brown, Driess, Esmail, Equi, Finn, Fusai,
  Groom, Hausman, Ichter, Jakubczak, Jones, Ke, Levine, Li-Bell, Mothukuri,
  Nair, Pertsch, Shi, Smith, Tanner, Vuong, Walling, Wang, and
  Zhilinsky]{black2025pi0}
Kevin Black, Noah Brown, Danny Driess, Adnan Esmail, Michael~Robert Equi,
  Chelsea Finn, Niccolo Fusai, Lachy Groom, Karol Hausman, Brian Ichter, Szymon
  Jakubczak, Tim Jones, Liyiming Ke, Sergey Levine, Adrian Li-Bell, Mohith
  Mothukuri, Suraj Nair, Karl Pertsch, Lucy~Xiaoyang Shi, Laura Smith, James
  Tanner, Quan Vuong, Anna Walling, Haohuan Wang, and Ury Zhilinsky.
\newblock {$\pi_0$: A Vision-Language-Action Flow Model for General Robot
  Control}.
\newblock In \emph{Proceedings of Robotics: Science and Systems}, 2025.

\bibitem[Caron et~al.(2021)Caron, Touvron, Misra, J{\'e}gou, Mairal,
  Bojanowski, and Joulin]{caron2021dino}
Mathilde Caron, Hugo Touvron, Ishan Misra, Herv{\'e} J{\'e}gou, Julien Mairal,
  Piotr Bojanowski, and Armand Joulin.
\newblock Emerging properties in self-supervised vision transformers.
\newblock In \emph{Proceedings of the IEEE/CVF International Conference on
  Computer Vision}, pages 9650--9660, 2021.

\bibitem[Chen et~al.(2024)Chen, Chen, Zhang, Wang, Liu, Zhou, Zhang, Wan, Zhou,
  and Sun]{chen2024mllmjudge}
Dongping Chen, Ruoxi Chen, Shilin Zhang, Yaochen Wang, Yinuo Liu, Huichi Zhou,
  Qihui Zhang, Yao Wan, Pan Zhou, and Lichao Sun.
\newblock {MLLM-as-a-Judge: Assessing Multimodal LLM-as-a-Judge with
  Vision-Language Benchmark}.
\newblock In \emph{Proceedings of the International Conference on Machine
  Learning}, pages 6562--6595, 2024.

\bibitem[Chen et~al.(2018)Chen, Rubanova, Bettencourt, and
  Duvenaud]{chen2018neuralode}
Ricky T.~Q. Chen, Yulia Rubanova, Jesse Bettencourt, and David~K. Duvenaud.
\newblock {Neural Ordinary Differential Equations}.
\newblock In \emph{Advances in Neural Information Processing Systems}, 2018.

\bibitem[Chi et~al.(2023)Chi, Feng, Du, Xu, Cousineau, Burchfiel, and
  Song]{chi2023diffusionpolicy}
Cheng Chi, Siyuan Feng, Yilun Du, Zhenjia Xu, Eric Cousineau, Benjamin C.~M.
  Burchfiel, and Shuran Song.
\newblock {Diffusion Policy: Visuomotor Policy Learning via Action Diffusion}.
\newblock In \emph{Proceedings of Robotics: Science and Systems}, 2023.

\bibitem[Chow et~al.(2025)Chow, Mao, Li, Seita, Guizilini, and
  Wang]{chow2025physbench}
Wei Chow, Jiageng Mao, Boyi Li, Daniel Seita, Vitor~Campagnolo Guizilini, and
  Yue Wang.
\newblock {PhysBench: Benchmarking and Enhancing Vision-Language Models for
  Physical World Understanding}.
\newblock In \emph{International Conference on Learning Representations}, 2025.

\bibitem[Fan et~al.(2025)Fan, Shen, Cheng, Chen, Liang, and Liu]{fan2025orwcfm}
Jiajun Fan, Shuaike Shen, Chaoran Cheng, Yuxin Chen, Chumeng Liang, and Ge Liu.
\newblock {Online Reward-Weighted Fine-Tuning of Flow Matching with Wasserstein
  Regularization}.
\newblock In \emph{International Conference on Learning Representations}, 2025.

\bibitem[He et~al.(2026)He, Feng, Ge, Niu, Zhang, Ma, Song, Liu, and
  Li]{he2026neighborgrpo}
Dailan He, Guanlin Feng, Xingtong Ge, Yazhe Niu, Yi Zhang, Bingqi Ma, Guanglu
  Song, Yu Liu, and Hongsheng Li.
\newblock {Neighbor GRPO: Contrastive ODE Policy Optimization Aligns Flow
  Models}.
\newblock In \emph{Proceedings of the IEEE/CVF Conference on Computer Vision
  and Pattern Recognition}, pages 6033--6042, 2026.

\bibitem[He et~al.(2016)He, Zhang, Ren, and Sun]{he2016resnet}
Kaiming He, Xiangyu Zhang, Shaoqing Ren, and Jian Sun.
\newblock Deep residual learning for image recognition.
\newblock In \emph{Proceedings of the IEEE Conference on Computer Vision and
  Pattern Recognition}, pages 770--778, 2016.

\bibitem[He et~al.(2024)He, Jiang, Zhang, Ku, Soni, Siu, Chen, Chandra, Jiang,
  Arulraj, Wang, Do, Ni, Lyu, Narsupalli, Fan, Lyu, Lin, and
  Chen]{he2024videoscore}
Xuan He, Dongfu Jiang, Ge Zhang, Max Ku, Achint Soni, Sherman Siu, Haonan Chen,
  Abhranil Chandra, Ziyan Jiang, Aaran Arulraj, Kai Wang, Quy~Duc Do, Yuansheng
  Ni, Bohan Lyu, Yaswanth Narsupalli, Rongqi Fan, Zhiheng Lyu, Bill~Yuchen Lin,
  and Wenhu Chen.
\newblock {VideoScore: Building Automatic Metrics to Simulate Fine-grained
  Human Feedback for Video Generation}.
\newblock In \emph{Proceedings of the 2024 Conference on Empirical Methods in
  Natural Language Processing}, pages 2105--2123, 2024.

\bibitem[Ho et~al.(2020)Ho, Jain, and Abbeel]{ho2020ddpm}
Jonathan Ho, Ajay Jain, and Pieter Abbeel.
\newblock {Denoising Diffusion Probabilistic Models}.
\newblock In \emph{Advances in Neural Information Processing Systems}, 2020.

\bibitem[Hoque et~al.(2026)Hoque, Huang, Yoon, Sivapurapu, and
  Zhang]{hoque2025egodex}
Ryan Hoque, Peide Huang, David~J. Yoon, Mouli Sivapurapu, and Jian Zhang.
\newblock {EgoDex: Learning Dexterous Manipulation from Large-Scale Egocentric
  Video}.
\newblock In \emph{International Conference on Learning Representations}, 2026.

\bibitem[Huo et~al.(2026)Huo, Song, and Luo]{huo2026flowjepa}
Yanchen Huo, Ziying Song, and Yadan Luo.
\newblock {Flow-JEPA: Robust Latent Dynamics for JEPA World Models via Flow
  Matching}, 2026.
\newblock arXiv preprint arXiv:2608.29029.

\bibitem[Lipman et~al.(2023)Lipman, Chen, Ben-Hamu, Nickel, and
  Le]{lipman2023flowmatching}
Yaron Lipman, Ricky T.~Q. Chen, Heli Ben-Hamu, Maximilian Nickel, and Matthew
  Le.
\newblock {Flow Matching for Generative Modeling}.
\newblock In \emph{International Conference on Learning Representations}, 2023.

\bibitem[Liu et~al.(2025)Liu, Liu, Liang, Li, Liu, Wang, Wan, Zhang, and
  Ouyang]{liu2025flowgrpo}
Jie Liu, Gongye Liu, Jiajun Liang, Yangguang Li, Jiaheng Liu, Xintao Wang,
  Pengfei Wan, Di Zhang, and Wanli Ouyang.
\newblock {Flow-GRPO: Training Flow Matching Models via Online RL}.
\newblock In \emph{Advances in Neural Information Processing Systems}, 2025.

\bibitem[Maes et~al.(2026)Maes, Le~Lidec, Scieur, LeCun, and
  Balestriero]{maes2026lewm}
Lucas Maes, Quentin Le~Lidec, Damien Scieur, Yann LeCun, and Randall
  Balestriero.
\newblock {LeWorldModel: Stable End-to-End Joint-Embedding Predictive
  Architecture from Pixels}.
\newblock In \emph{Advances in Neural Information Processing Systems}, 2026.
\newblock Accepted; to appear.

\bibitem[Mur-Labadia et~al.(2026)Mur-Labadia, Muckley, Bar, Assran, Sinha,
  Rabbat, LeCun, Ballas, and Bardes]{murlabadia2026vjepa21}
Lorenzo Mur-Labadia, Matthew Muckley, Amir Bar, Mahmoud Assran, Koustuv Sinha,
  Michael Rabbat, Yann LeCun, Nicolas Ballas, and Adrien Bardes.
\newblock {V-JEPA 2.1: Unlocking Dense Features in Video Self-Supervised
  Learning}.
\newblock In \emph{Computer Vision -- ECCV 2026}, pages 671--689. Springer,
  2026.

\bibitem[Nair et~al.(2023)Nair, Rajeswaran, Kumar, Finn, and
  Gupta]{nair2023r3m}
Suraj Nair, Aravind Rajeswaran, Vikash Kumar, Chelsea Finn, and Abhinav Gupta.
\newblock {R3M}: A universal visual representation for robot manipulation.
\newblock In \emph{Proceedings of the Conference on Robot Learning}, pages
  892--909, 2023.

\bibitem[Park et~al.(2026)Park, Choi, Kang, Lee, Shin, and
  Shim]{park2026perceptualbias}
Seojeong Park, Jiho Choi, Junyong Kang, Seonho Lee, Jaeyo Shin, and Hyunjung
  Shim.
\newblock {Mitigating Perceptual Judgment Bias in Multimodal LLM-as-a-Judge via
  Perceptual Perturbation and Reward Modeling}.
\newblock In \emph{Proceedings of the International Conference on Machine
  Learning}, pages 96645--96672, 2026.

\bibitem[Peng et~al.(2019)Peng, Kumar, Zhang, and Levine]{peng2019awr}
Xue~Bin Peng, Aviral Kumar, Grace Zhang, and Sergey Levine.
\newblock {Advantage-Weighted Regression: Simple and Scalable Off-Policy
  Reinforcement Learning}, 2019.
\newblock arXiv preprint arXiv:1910.00177.

\bibitem[Peters and Schaal(2007)]{peters2007rwr}
Jan Peters and Stefan Schaal.
\newblock {Reinforcement Learning by Reward-Weighted Regression for Operational
  Space Control}.
\newblock In \emph{Proceedings of the International Conference on Machine
  Learning}, pages 745--750, 2007.

\bibitem[Pfrommer et~al.(2025)Pfrommer, Huang, and Sojoudi]{pfrommer2025rwfm}
Samuel Pfrommer, Yixiao Huang, and Somayeh Sojoudi.
\newblock {Reinforcement Learning for Flow-Matching Policies}, 2025.
\newblock arXiv preprint arXiv:2507.15073.

\bibitem[Rafailov et~al.(2023)Rafailov, Sharma, Mitchell, Manning, Ermon, and
  Finn]{rafailov2023dpo}
Rafael Rafailov, Archit Sharma, Eric Mitchell, Christopher~D. Manning, Stefano
  Ermon, and Chelsea Finn.
\newblock {Direct Preference Optimization: Your Language Model is Secretly a
  Reward Model}.
\newblock In \emph{Advances in Neural Information Processing Systems}, 2023.

\bibitem[Shao et~al.(2024)Shao, Wang, Zhu, Xu, Song, Bi, Zhang, Zhang, Li, Wu,
  and Guo]{shao2024deepseekmath}
Zhihong Shao, Peiyi Wang, Qihao Zhu, Runxin Xu, Junxiao Song, Xiao Bi, Haowei
  Zhang, Mingchuan Zhang, Y.~K. Li, Y. Wu, and Daya Guo.
\newblock {DeepSeekMath: Pushing the Limits of Mathematical Reasoning in Open
  Language Models}, 2024.
\newblock arXiv preprint arXiv:2402.03300.

\bibitem[Sharma et~al.(2026)Sharma, Sun, Lu, Zhang, Liu, and
  Yang]{sharma2026worldgymnast}
Ansh~Kumar Sharma, Yixiang Sun, Ninghao Lu, Yunzhe Zhang, Jiarao Liu, and
  Sherry Yang.
\newblock {World-Gymnast: Training Robots with Reinforcement Learning in a
  World Model}.
\newblock In \emph{ICLR 2026 the 2nd Workshop on World Models: Understanding,
  Modelling and Scaling}, 2026.

\bibitem[Sohl-Dickstein et~al.(2015)Sohl-Dickstein, Weiss, Maheswaranathan, and
  Ganguli]{sohldickstein2015diffusion}
Jascha Sohl-Dickstein, Eric~A. Weiss, Niru Maheswaranathan, and Surya Ganguli.
\newblock {Deep Unsupervised Learning using Nonequilibrium Thermodynamics}.
\newblock In \emph{Proceedings of the International Conference on Machine
  Learning}, pages 2256--2265, 2015.

\bibitem[Song et~al.(2021)Song, Sohl-Dickstein, Kingma, Kumar, Ermon, and
  Poole]{song2021scorebased}
Yang Song, Jascha Sohl-Dickstein, Diederik~P. Kingma, Abhishek Kumar, Stefano
  Ermon, and Ben Poole.
\newblock {Score-Based Generative Modeling through Stochastic Differential
  Equations}.
\newblock In \emph{International Conference on Learning Representations}, 2021.

\bibitem[Wen et~al.(2026)Wen, Xu, Lei, Dai, Liu, and Huang]{wen2026slotjepa}
Peisong Wen, Qianqian Xu, Minye Lei, Siran Dai, Yang Liu, and Qingming Huang.
\newblock {Slot-JEPA: Object-Structured Prediction Interfaces for Latent World
  Models}, 2026.
\newblock arXiv preprint arXiv:2610.28074.

\bibitem[Wu et~al.(2024)Wu, Chen, Pan, Liu, Liu, Dai, Gao, Ma, Wu, Wang,
  et~al.]{wu2024deepseekvl2}
Zhiyu Wu, Xiaokang Chen, Zizheng Pan, Xingchao Liu, Wen Liu, Damai Dai, Huazuo
  Gao, Yiyang Ma, Chengyue Wu, Bingxuan Wang, et~al.
\newblock {DeepSeek-VL2: Mixture-of-Experts Vision-Language Models for Advanced
  Multimodal Understanding}, 2024.
\newblock arXiv preprint arXiv:2412.10302.

\bibitem[Zhang et~al.(2026)Zhang, Li, He, Nagarajan, Chen, Lu, Li, and
  Fu]{zhang2026thinkjepa}
Haichao Zhang, Yijiang Li, Shwai He, Tushar Nagarajan, Mingfei Chen, Jianglin
  Lu, Ang Li, and Yun Fu.
\newblock {ThinkJEPA: Empowering Latent World Models with Large Vision-Language
  Reasoning Model}.
\newblock In \emph{Advances in Neural Information Processing Systems}, 2026.
\newblock Accepted; to appear.

\bibitem[Zhou et~al.(2025)Zhou, Pan, LeCun, and Pinto]{zhou2025dinowm}
Gaoyue Zhou, Hengkai Pan, Yann LeCun, and Lerrel Pinto.
\newblock {DINO-WM: World Models on Pre-trained Visual Features Enable
  Zero-shot Planning}.
\newblock In \emph{Proceedings of the International Conference on Machine
  Learning}, pages 79115--79135. PMLR, 2025.

\end{thebibliography}
}

\captionsetup{font=small,labelfont=bf,hypcap=false}
\newif\ifqualfigs
\qualfigstrue
\setlist[enumerate]{leftmargin=*,itemsep=2pt,topsep=4pt}
\setlist[itemize]{leftmargin=*,itemsep=2pt,topsep=4pt}
\lstset{
    basicstyle=\ttfamily\fontsize{8.3}{9.7}\selectfont,
    breaklines=true,
    breakatwhitespace=false,
    columns=fullflexible,
    keepspaces=false,
    showstringspaces=false,
    frame=single,
    rulecolor=\color{black!22},
    backgroundcolor=\color{black!2},
    framesep=4pt,
    xleftmargin=5pt,
    xrightmargin=5pt,
    linewidth=\dimexpr\linewidth-10pt\relax,
    aboveskip=6pt,
    belowskip=7pt,
    abovecaptionskip=3pt,
    breakindent=0pt
}
\renewcommand{\arraystretch}{1.1}
\newcommand{\sg}{\operatorname{sg}}
\newcommand{\softmax}{\operatorname{softmax}}
\newcommand{\E}{\mathbb{E}}
\raggedbottom
\setlength{\textfloatsep}{10pt plus 2pt minus 2pt}
\setlength{\dbltextfloatsep}{10pt plus 2pt minus 2pt}
\setlength{\dblfloatsep}{9pt plus 2pt minus 2pt}
\setlength{\floatsep}{9pt plus 2pt minus 2pt}
\setlength{\intextsep}{9pt plus 2pt minus 2pt}
\renewcommand{\topfraction}{0.95}
\renewcommand{\bottomfraction}{0.9}
\renewcommand{\textfraction}{0.05}
\renewcommand{\dbltopfraction}{0.95}
\renewcommand{\floatpagefraction}{0.85}
\renewcommand{\dblfloatpagefraction}{0.85}
\setcounter{topnumber}{4}
\setcounter{bottomnumber}{3}
\setcounter{totalnumber}{6}
\setcounter{dbltopnumber}{3}
\lefthyphenmin=2
\righthyphenmin=3

\section*{Supplementary Material}

\noindent\textbf{Overview.}
This supplement provides a reproducible account of the outcome-review
pipeline and additional evidence for how selective, group-relative feedback
improves latent future prediction. We first detail the training-time judgment
interface and feedback pathway (Sec.~\ref{sec:sup_algorithm}), then report
feedback-admission statistics and concrete group-level decisions
(Sec.~\ref{sec:sup_admission}). We analyze the complementary contributions of
semantic and geometric evidence and the role of group-relative versus
absolute-score weighting (Sec.~\ref{sec:sup_complementarity}), test
robustness across MLLM reviewers (Sec.~\ref{sec:sup_cross_mllm}), and examine
optimization dynamics across EgoDex, Maze, MazeR, and Physion
(Sec.~\ref{sec:sup_training_curves}). Reviewer instructions,
admission diagnostics, and implementation details follow.

\appendix

\section{Training-Time Outcome Review and Optimization}
\label{sec:sup_algorithm}

\subsection{Training interface and information flow}

JudgeJEPA combines a frozen video encoder, a trainable JEPA predictor,
and a conditional flow model. Given observed video context $X_t$, the
predictor produces future visual features $\hat Z_{t+}$, from which the
conditioning interface constructs $c_\theta$. Independent Gaussian
initializations yield $K$ future hypotheses under the same context. The
resulting outcomes are rendered into task-specific visualizations for
multimodal assessment.

During training, the reviewer can also inspect a reference future from
the training data. This provides a common visual anchor against which
predicted contact sequences, motion continuity, and goal attainment can be
judged. The geometric assessor evaluates agreement with the corresponding
observed future or task goal. At test time, both the reference future and
the multimodal reviewer are removed: predictions depend only on observed
context and the task's standard prediction or planning interface.

\begin{table*}[!t]

\centering
\caption{Observable evidence presented to the multimodal reviewer.
All references are provided during training only.}
\label{tab:sup_evidence}
\small
\begin{tabularx}{\linewidth}{@{}lX X@{}}
\toprule
Benchmark & Candidate outcome & Reviewer reference \\
\midrule
EgoDex & Future 3D hand trajectories overlaid on frames & Aligned future hand trajectory \\
Physion & Four predicted object-motion sequences (A--D) & Observed scene and ground-truth future frames \\
Maze / MazeR & Planned trajectory in the current maze & Aligned reference trajectory and goal region \\
\bottomrule
\end{tabularx}

\end{table*}

\subsection{Group-relative feedback updates}

Let $\mathcal G=\{y_1,\ldots,y_K\}$ denote a candidate group generated
under the same visual context. The reviewer returns semantic scores or a
group ranking, while geometric measurements provide a complementary
assessment of outcome quality. After orienting both signals so that larger
values indicate better outcomes, the combined quality is
\begin{equation}
 r_i=\alpha q_i^{\mathrm{geo}}+(1-\alpha)s_i,\qquad
 w_i=\frac{\exp(r_i/\tau)}{\sum_{j=1}^{K}\exp(r_j/\tau)}.
 \label{eq:sup_weights}
\end{equation}
For the reported experiments, the geometric/semantic mixture is
$\alpha/(1-\alpha)=0.25/0.75$ and the group-softmax temperature is
$\tau=0.25$. Both evaluations are performed within the same context,
avoiding comparisons between unrelated trajectories or scenes.

\noindent\textbf{Single-candidate control ($K=1$).}
The $K=1$ point in the main-paper group-size study uses an
absolute-feedback control with a matched number of feedback-update steps.
With a singleton, group softmax would give $w_1=1$ regardless of
candidate quality and therefore carry no relative preference information.
We instead bypass group-contrast admission and directly weight the
flow-matching regression by the MLLM's absolute semantic score
$s_1\in[0,1]$:
\begin{equation}
 \mathcal L_{K=1}=\sg(s_1)\,\mathcal L_{\mathrm{FM}}^{(1)}.
 \label{eq:sup_single_candidate}
\end{equation}
This keeps feedback-guided training active for a single candidate,
while retaining future-latent supervision and the same update budget.
For $K\geq2$, JudgeGRFO uses within-group relative weights and
benchmark-specific selective admission. The $K=1$ result is thus a
matched-step single-candidate feedback control, rather than a
single-member instance of group-relative weighting.

Candidate endpoints $\bar y_i=\sg(y_i)$ and preference weights
$\bar w_i=\sg(w_i)$ are fixed during the regression update. The flow
matching path uses an independent source draw $\epsilon_i'$:
\begin{equation}
 \tilde x_s^{(i)}=(1-s)\epsilon_i'+s\bar y_i,
 \qquad u_i=\bar y_i-\epsilon_i'.
 \label{eq:sup_path}
\end{equation}
For admitted groups, the group-relative regression emphasizes better
futures through
\begin{equation}
\begin{aligned}
 \mathcal L_{\mathrm w}(\mathcal G,c_\theta)
 &=\sum_{i=1}^{K}\bar w_i\,
 \E_{s,\epsilon_i'}\!\bigl[\\[-1pt]
 &\quad\bigl\|v_\phi(\tilde x_s^{(i)},s,c_\theta)
       +b_\eta(c_\theta)-u_i\bigr\|_2^2\bigr].
\end{aligned}
 \label{eq:sup_wfm}
\end{equation}
The candidate-generation ODE is not differentiated through. Instead,
the predictor is updated through the newly evaluated, trainable
conditioning $c_\theta=C(\hat Z_{t+},\ldots)$, with
$\hat Z_{t+}=P_\theta(Z_t)$. Thus the contribution of the weighted
flow-matching term to the predictor parameters is
\begin{equation}
 \frac{\partial\mathcal L_{\mathrm w}}{\partial\theta}
 =\frac{\partial\mathcal L_{\mathrm w}}{\partial c_\theta}
  \frac{\partial c_\theta}{\partial\theta}.
 \label{eq:sup_grad}
\end{equation}
This pathway allows outcome preferences to shape the predicted visual
conditioning, while future-latent prediction supervision maintains
agreement with observed dynamics. Equation~\eqref{eq:sup_grad} describes
the preference-weighted contribution specifically; the complete
training objective also includes its non-preference supervisory terms.

\begin{algorithm}[t]
\captionsetup{font=small,labelfont=bf,textfont=bf,labelsep=colon}
\caption{JudgeJEPA feedback refinement.}
\label{alg:feedback_refinement}
\small
\algrenewcommand{\algorithmicindent}{1em}
\noindent\textbf{Input:}\par
\noindent\hspace*{1em}\begin{minipage}{\dimexpr\linewidth-1em\relax}
Training data $\mathcal D$; frozen encoder $E$;\\
Trainable parameters $(\theta,\phi,\eta)$; group size $K$;\\
$\alpha,\tau,\lambda_{\mathrm{lat}},\lambda_{\mathrm{GRFO}}$.
\end{minipage}\par\smallskip
\noindent\textbf{Process:}\par
\noindent\begin{minipage}{\linewidth}
\algrenewcommand{\alglinenumber}[1]{\footnotesize #1:}
\begin{algorithmic}[1]
\For{each training context $(X_t,X_t^+,g)$}
    \State $Z_t\gets E(X_t)$; $\widehat Z_t^+\gets P_\theta(Z_t)$
    \State $c_\theta\gets C(Z_t,\widehat Z_t^+,g)$
    \State Compute $\mathcal L_{\mathrm{lat}}$ by Eq.~\eqref{eq:prelim_latent}
    \For{$i=1,\ldots,K$}
        \State Draw $\epsilon_i\sim\mathcal N(0,I)$ independently
        \State $y_i\gets\sg(\Call{EulerSolve}{\epsilon_i,c_\theta;\phi,\eta})$ \hfill (Eq.~\ref{eq:method_sampling})
        \State $\omega_i\gets\mathcal R(X_t,y_i,g)$
    \EndFor
    \State Use aligned review evidence $\omega^+$ when available
    \If{$K=1$}
        \State $\gamma\gets1$; $w_1\gets M(\omega_1,\omega^+,g)$ \hfill (Eq.~\ref{eq:sup_single_candidate})
    \Else
        \State Obtain oriented scores $\{s_i,q_i^{\mathrm{geo}}\}$ by Eq.~\eqref{eq:method_reward}
        \State $r_i\gets\alpha q_i^{\mathrm{geo}}+(1-\alpha)s_i$ for all $i$
        \State $(\gamma,\mathbf r)\gets\Call{TaskAdmission}{\{\omega_i,s_i,q_i^{\mathrm{geo}},r_i\},g}$ \hfill (Sec.~\ref{sec:sup_admission})

        \If{$\gamma=1$}
            \State $\mathbf w\gets\softmax(\mathbf r/\tau)$
        \EndIf
    \EndIf
    \State $\widehat{\mathcal L}_{\mathrm{fb}}\gets0$
    \If{$\gamma=1$}
        \For{$i=1,\ldots,K$}
            \State $\bar y_i\gets\sg(y_i)$; $\bar w_i\gets\sg(w_i)$
            \State Draw fresh $\epsilon_i'\sim\mathcal N(0,I)$, $s\sim\mathcal U(s_{\min},s_{\max})$
            \State $\tilde x_s^{(i)}\gets(1-s)\epsilon_i'+s\bar y_i$; $u_i\gets\bar y_i-\epsilon_i'$
            \State $\hat u_i\gets v_\phi(\tilde x_s^{(i)},s,c_\theta)+b_\eta(c_\theta)$
            \State $\widehat{\mathcal L}_{\mathrm{fb}}\gets\widehat{\mathcal L}_{\mathrm{fb}}+\bar w_i\|\hat u_i-u_i\|_2^2$
        \EndFor
    \EndIf
    \State $\mathcal L\gets\lambda_{\mathrm{lat}}\mathcal L_{\mathrm{lat}}+\lambda_{\mathrm{GRFO}}\widehat{\mathcal L}_{\mathrm{fb}}$
    \State Update $(\theta,\phi,\eta)$ using $\nabla_{\theta,\phi,\eta}\mathcal L$
\EndFor
\end{algorithmic}
\end{minipage}\par\smallskip
\noindent\textbf{Output:}\par
\noindent\hspace*{1em}Refined parameters $(\theta,\phi,\eta)$.
\end{algorithm}

\section{Selective Admission: Coverage and Group-Level Evidence}
\label{sec:sup_admission}

Selective admission addresses a characteristic difficulty of multimodal
review: a candidate may be geometrically close to the recorded future
while violating an important physical event, and conversely, a fluent
semantic judgment may not be supported by the measured outcome.
JudgeJEPA therefore emphasizes comparisons that carry meaningful,
outcome-consistent evidence. Table~\ref{tab:sup_admission} summarizes
the actual decisions from the reported training records.
The same principle is instantiated through task-conditioned admission
rules, reflecting the evidence available for each benchmark. For
EgoDex, inconsistent semantic and geometric rankings reject the group;
Physion uses a group-level Spearman criterion ($\rho<-0.5$) to reject
strongly opposed rankings. This rank-correlation test is a task-specific
consistency check rather than an algebraically identical test to the
pairwise conflict indicator in the main text. Maze/MazeR first require
at least one goal-reaching candidate. When semantic scores have low
contrast or fail the geometric ranking check, the update can use
geometry-only preferences; a group is skipped when no successful
candidate or usable preference contrast remains. This distinguishes
\emph{semantic-evidence retention} from \emph{group admission} and
concentrates refinement on task-relevant candidate differences.
All such criteria concern the $K\geq2$ group-relative regime; the
matched-step $K=1$ control uses Eq.~\eqref{eq:sup_single_candidate}.

\begin{table*}[!t]

\centering
\caption{Selective-admission outcomes in the recorded feedback groups.
Admitted groups contribute a preference-refinement update, using
semantic--geometric weighting or permitted geometric fallback;
rejected groups do not. Counts refer to groups, not trajectories.}
\label{tab:sup_admission}
\small
\setlength{\tabcolsep}{5pt}
\begin{tabular}{@{}lrrrr@{}}
\toprule
 & EgoDex & Physion & Maze & MazeR \\
\midrule
Total groups & 600 & 64 & 80 & 80 \\
Admitted & 329 & 47 & 40 & 34 \\
Rejected: conflicting feedback & 263 & 17 & -- & -- \\
Rejected: uninformative / other & 8 & 0 & 5 & 1 \\
Rejected: no successful candidate & -- & -- & 35 & 45 \\
\midrule
Admitted fraction & 54.8\% & 73.4\% & 50.0\% & 42.5\% \\
\bottomrule
\end{tabular}

\end{table*}

\noindent\textbf{EgoDex.}
Across 600 recorded groups, 329 (54.8\%) contribute admitted
group-relative feedback, whereas 263 (43.8\%) are rejected for
semantic--geometric conflict; another eight groups do not contribute
an admitted preference update. In the final 40 feedback iterations,
267 of 480 groups (55.6\%) are admitted and 210 (43.8\%) are
rejected for conflict, showing a similar composition of decisions
over the later refinement phase.

\noindent\textbf{Maze and MazeR.}
For the $K=4$ experiments, 40/80 groups are admitted in Maze and
34/80 in MazeR. Groups with no goal-reaching candidate account for
35 and 45 rejections, respectively; five Maze groups and one MazeR
group offer insufficient residual preference contrast. For an otherwise
admissible group, unreliable semantic ordering can be replaced by
geometry-only weighting rather than rejecting the entire group.
This task-conditioned rule prioritizes examples with a demonstrated
route to the goal and a usable comparison for predictive refinement.

\noindent\textbf{Physion.}
Of the 64 reviewed groups, 47 (73.4\%) are admitted and 17 (26.6\%)
are rejected when the group-level Spearman correlation between semantic
and geometric rankings falls below $-0.5$. This task-specific summary
criterion checks consistency across all four candidates, while their
qualitative ordering concerns contact, support, containment, and event
transitions. It operationalizes the shared selective-feedback principle
at the level of a complete physical-event comparison.

\subsection{Accepted and rejected groups}
\label{sec:sup_examples}

Table~\ref{tab:sup_examples} gives concrete feedback decisions.
The accepted examples exhibit a coherent distinction between preferred
and less preferred candidates. Rejected examples show cases in which
the available judgments cannot support the same update.

\begin{table*}[!t]

\centering
\caption{Representative group-level review outcomes. The trajectory
errors and reviewer scores are from the recorded groups; Maze clip 55956
weights are recomputed using the explicit unit-range normalization below.
Candidate indices follow their original evaluation order.}
\label{tab:sup_examples}
\small
\begin{tabularx}{\linewidth}{@{}>{\raggedright\arraybackslash}p{1.14in}>{\raggedright\arraybackslash}p{0.67in}X@{}}
\toprule
Task / group & Decision & Recorded evidence \\
\midrule
EgoDex, clip 1680 (iter. 7) & Admitted & ADEs
0.023, 0.030, 0.025, 0.033 m; reviewer scores
0.85, 0.60, 0.60, 0.40; rank correlation $0.95$. \\
EgoDex, clip 88 (iter. 31) & Rejected & Semantic and geometric
orderings conflicted; candidate ADEs were
0.149, 0.177, 0.148, 0.175 m. \\
Maze, clip 55956 & Admitted & Terminal errors
0.25, 0.76, 0.52, 0.55 m; reviewer scores
1.0, 0.5, 1.0, 0.5; recomputed weights
0.557, 0.046, 0.328, 0.069. \\
Maze, clip 89 & Rejected & All four candidates reached the
goal, with terminal errors between 0.09 and 0.29 m;
all received semantic score 1.0. \\
Physion, Support & Admitted & Reviewer scores
0.5, 1.0, 0.5, 0; Spearman $0.80$;
weights 0.16, 0.73, 0.10, 0.01. \\
Physion, Dominoes & Rejected & Reviewer scores
1.0, 0.67, 0.33, 0; Spearman $-1.0$.
The geometric and semantic preferences were reversed. \\
\bottomrule
\end{tabularx}

\end{table*}

\noindent\textbf{Reproducible Maze weight calculation.}
For the four candidates in Maze clip 55956, let $e_i$ denote the
reported terminal error. We express their geometric quality on a
common unit scale by groupwise min--max normalization,
\begin{equation}
 q_i^{\mathrm{geo}}=\frac{e_{\max}-e_i}{e_{\max}-e_{\min}}.
 \label{eq:sup_maze_example_norm}
\end{equation}
Here $e_{\min}=0.25$ and $e_{\max}=0.76$ m.
The resulting geometric qualities are
$(1.000,0.000,0.471,0.412)$. Combining these with the recorded
semantic scores $(1.0,0.5,1.0,0.5)$ at $\alpha=0.25$ yields
$r=(1.000,0.375,0.868,0.478)$. Applying group softmax with
$\tau=0.25$ gives
$w=(0.557,0.046,0.328,0.069)$, whose entries sum to one
up to rounding. This explicitly normalized reconstruction
illustrates how geometry discriminates the two candidates that
both receive the highest semantic score.

\noindent\textbf{A consistent preference signal.}
In the accepted EgoDex group, the trajectory with the lowest ADE
(0.023 m) also receives the highest semantic score (0.85), while
the remaining hypotheses contribute lower-weight contrasts.
For the accepted Maze group, the smallest terminal error (0.25 m)
receives the largest reconstructed weight (0.557). In Physion's accepted
Support group, candidate B concentrates 73\% of the total weight,
consistent with its highest semantic rating and geometric agreement.

\noindent\textbf{Ambiguity-aware rejection.}
The Maze group with four successful trajectories has no semantic
separation, despite small differences in terminal distance. In the
Physion Dominoes group, a Spearman coefficient of $-1$ exposes an
exact reversal between semantic and geometric orderings. Neither
group provides a reliable preference ordering for the corresponding
group-relative update. These examples illustrate the practical role
of selective feedback admission beyond merely assigning larger
weights to higher-scoring candidates.

\section{Complementarity of Semantic and Geometric Feedback}
\label{sec:sup_complementarity}

The two evidence sources reflect different aspects of future quality.
Geometric signals quantify measurable trajectory or goal agreement,
whereas reference-conditioned multimodal review can also emphasize
temporal continuity and task-specific event interpretation.
Their combination allows similar displacement errors to be
distinguished by the physical consequences represented in the
visualized futures.

\begin{table*}[!t]

\centering
\caption{Controlled feedback ablations for complementary evidence
and selective admission. Entries are accuracy/success rates in percent
(\%); differences between methods are expressed in percentage points.
Higher is better.}
\label{tab:sup_complementarity}
\small
\setlength{\tabcolsep}{5pt}
\begin{tabular}{@{}lrrrr@{}}
\toprule
 & EgoDex & Physion & Maze & MazeR \\
\midrule
Semantic only & 51.08 & 77.93 & 92 & 90 \\
Geometry only & 44.59 & 76.24 & 88 & 88 \\
Without selective admission & 50.41 & 79.21 & 96 & 94 \\
Flow-only update & 52.16 & 79.15 & 96 & 94 \\
\textbf{JudgeJEPA} & \textbf{59.75} & \textbf{79.67} & \textbf{100} & \textbf{96} \\
\bottomrule
\end{tabular}

\end{table*}

The full method improves EgoDex accuracy by 8.67 percentage points
over semantic-only feedback and 15.16 points over geometry-only
feedback. It also improves Physion accuracy over each single-source
variant and yields the highest success on Maze and MazeR. Removing
selective admission reduces EgoDex accuracy by 9.34 points and
Maze success by four points. These changes are consistent with the
role of the gate: preference updates are most useful when the
candidate comparison offers a meaningful and reliable distinction.

Importantly, the geometric assessor is not required to function
as a replacement for event-level interpretation. A trajectory with
low average displacement can still exhibit a misleading interaction
at a key instant. Conversely, a visually fluent assessment can
conflict with directly observable outcome measurements.
Joint evidence and selective admission enable the learning signal
to reflect both types of information.

\subsection{Absolute-score weighting versus group-relative feedback}
\label{sec:sup_absolute}

We further isolate the learning signal induced by \emph{relative}
candidate quality. The absolute-score variants use the same
candidate-generation and flow-matching interface, but assign each
candidate a regression coefficient directly from its reward instead
of normalizing a group's rewards with softmax. With
$K=4$, these controlled comparisons differ from the $K=1$
single-candidate sensitivity control, which uses the MLLM-only
absolute score and bypasses the contrast gate
(Eq.~\eqref{eq:sup_single_candidate}). With
$\ell_k=\mathcal L_{\mathrm{FM}}(\bar y_k,c_\theta)$ and fixed
candidate targets, the two updates are
\begin{equation}
\begin{aligned}
 \mathcal L_{\mathrm{abs}}
   &=\frac{1}{K}\sum_{k=1}^{K}\bar r_k\,\ell_k,
   \qquad\bar r_k=\sg(r_k),\\
 \mathcal L_{\mathrm{rel}}
   &=\sum_{k=1}^{K}\bar w_k\,\ell_k,\\
 \bar w_k&=\sg\!\left(\frac{\exp(r_k/\tau)}
           {\sum_j\exp(r_j/\tau)}\right),\quad \tau=0.25.
\end{aligned}
\label{eq:sup_abs_rel}
\end{equation}
The \textit{absolute semantic} variant sets $r_k=s_k$ using the
reviewer's score; the \textit{absolute semantic + geometry} variant
uses $r_k=0.75s_k+0.25q_k^{\mathrm{geo}}$.
Thus, both absolute-score controls preserve the reported
flow-regression formulation, whereas the full method assigns
\emph{competitive, context-dependent} weights to the candidates.

\begin{table*}[!t]

\centering
\caption{Absolute-score versus group-relative feedback on
trajectory prediction (EgoDex) and physical-event prediction
(Physion). ADE and FDE are in meters, accuracy is in percent,
and higher ROC-AUC is better. The full method uses
group-relative softmax weights.}
\label{tab:sup_absolute_egophys}
\small
\setlength{\tabcolsep}{5pt}
\begin{tabular}{@{}lrrrrr@{}}
\toprule
 & \multicolumn{3}{c}{EgoDex} & \multicolumn{2}{c}{Physion} \\
\cmidrule(lr){2-4}\cmidrule(l){5-6}
Weighting & ADE $\downarrow$ & FDE $\downarrow$ & Acc. $\uparrow$ & Acc. $\uparrow$ & ROC-AUC $\uparrow$ \\
\midrule
Absolute semantic & 0.063 & 0.089 & 47.73 & 77.25 & 0.843 \\
Absolute semantic + geometry & 0.061 & 0.088 & 51.28 & 77.83 & 0.851 \\
\textbf{Group-relative (JudgeJEPA)} & \textbf{0.0553} & \textbf{0.0801} & \textbf{59.75} & \textbf{79.67} & \textbf{0.866} \\
\bottomrule
\end{tabular}

\end{table*}

\begin{table*}[!t]

\centering
\caption{Absolute-score versus group-relative feedback on
goal-conditioned planning. Success is reported in percent and terminal
distance in environment units.}
\label{tab:sup_absolute_maze}
\small
\setlength{\tabcolsep}{5pt}
\begin{tabular}{@{}lrrrr@{}}
\toprule
 & \multicolumn{2}{c}{Maze} & \multicolumn{2}{c}{MazeR} \\
\cmidrule(lr){2-3}\cmidrule(l){4-5}
Weighting & Success $\uparrow$ & Distance $\downarrow$ & Success $\uparrow$ & Distance $\downarrow$ \\
\midrule
Absolute semantic & 96 & 0.433 & 90 & 0.525 \\
Absolute semantic + geometry & 98 & 0.422 & 92 & 0.477 \\
\textbf{Group-relative (JudgeJEPA)} & \textbf{100} & \textbf{0.373} & \textbf{96} & \textbf{0.461} \\
\bottomrule
\end{tabular}

\end{table*}

Across all four benchmarks, adding geometric evidence improves the
absolute-score variant, while group-relative weighting provides a
further, consistent gain. Relative to absolute semantic + geometry,
JudgeJEPA raises EgoDex accuracy by 8.47 percentage points and
reduces ADE from $0.061$ to $0.0553$\,m; Physion accuracy rises by
1.84 points and ROC-AUC by $0.015$. Maze and MazeR success improve
by 2 and 4 points, respectively, with smaller terminal distances.
These gains extend across continuous trajectory regression,
physical-event classification, and goal-conditioned planning.

The distinction follows directly from the weighting rules in
Eq.~\eqref{eq:sup_abs_rel}. For a shared score offset $a$ within a
candidate group, the relative weights satisfy
$\softmax((\mathbf r+a\mathbf 1)/\tau)
=\softmax(\mathbf r/\tau)$: the common scoring baseline cancels.
Their pairwise ratio is
\begin{equation}
 \frac{w_i}{w_j}=\exp\!\left(\frac{r_i-r_j}{\tau}\right),
 \label{eq:sup_relative_ratio}
\end{equation}
so the update depends on \emph{which future is better under the same
context} and on the strength of that local distinction. For example,
scores $(1.0,0.5,0.5,0.2)$ yield approximately
$(0.76,0.10,0.10,0.03)$ after softmax at $\tau=0.25$, concentrating
regression on the preferred future. Direct absolute weighting instead
preserves the original linear score ratios and retains a larger
relative contribution from lower-ranked candidates.

Absolute scores also determine the \emph{total} scale of their
preference loss. For nonnegative rewards and mean score $\bar r>0$,
\begin{equation}
 \mathcal L_{\mathrm{abs}}
 =\bar r\sum_{k=1}^{K}
     \frac{r_k}{\sum_j r_j}\,\ell_k,\qquad
 \bar r=\frac{1}{K}\sum_{k=1}^{K}r_k.
 \label{eq:sup_absolute_scale}
\end{equation}
Consequently, absolute-score updates vary with both a reviewer's
score baseline and the candidate ordering. Group softmax fixes the
sum of candidate weights at one and allocates that weight according
to within-context quality. This property is particularly useful
when valid futures share a difficult visual context: a modest
overall score need not diminish the learning signal from the best
available trajectory. The recorded EgoDex admitted groups have a
mean semantic-score range of approximately $0.13$, illustrating
the fine-grained relative distinctions exploited by this update.

\subsection{Cross-MLLM Robustness}
\label{sec:sup_cross_mllm}

\noindent\textbf{Reviewer substitution.}
We examine whether outcome-aware refinement transfers across MLLM
reviewer families by replacing DeepSeek-V4.1-Flash-1017 with
Qwen3.8-Flash. Both reviewers are accessed via APIs. For each benchmark,
the two refinement runs start from the same checkpoint and use the
same number of training epochs and training configuration, including
candidate generation, reward fusion, and selective admission.
The V-JEPA + FM results from the main paper provide a common
architecture-matched reference without outcome feedback.
Table~\ref{tab:sup_cross_mllm} compares the resulting predictive
performance across all four benchmarks.

\begin{table*}[!t]

\centering
\caption{\textbf{Robustness across MLLM reviewers.}
JudgeJEPA is refined with either DeepSeek-V4.1-Flash-1017 or
Qwen3.8-Flash under matched initialization and training settings.
The V-JEPA + FM baseline uses V-JEPA 2 for EgoDex/Physion and
V-JEPA 2.1 for Maze/MazeR. Green superscripts show absolute gains
over this baseline ($\uparrow$: increase; $\downarrow$: reduction),
in percentage points for accuracy (Acc.) and success (S), and in
original units otherwise. ADE/FDE are in meters; D is mean terminal
distance. Best values are in bold.}
\label{tab:sup_cross_mllm}
\small
\setlength{\tabcolsep}{0pt}
\renewcommand{\arraystretch}{1.13}
\newlength{\crossunit}
\setlength{\crossunit}{\dimexpr(\linewidth-100pt)/20\relax}
\newcommand{\crosscell}[2]{\multicolumn{#1}{c}{\makebox[\dimexpr\crossunit*#1\relax][c]{#2}}}
\newcommand{\crosslabel}[1]{\makebox[100pt][l]{#1}}
\newcommand{\crossval}[1]{\makebox[28pt][r]{#1}}
\newcommand{\crossgain}[2]{\makebox[28pt][l]{\textsuperscript{{\color{green!50!black}\normalfont\fontsize{7}{8}\selectfont\ensuremath{#1}#2}}}}
\newcommand{\crossbase}[1]{\crossval{#1}\makebox[28pt]{}}
\begin{tabular}{@{}l*{20}{c}@{}}
\toprule
\multirow{2}{*}[-1.3pt]{\crosslabel{\textbf{Reviewer}}} & \crosscell{12}{\textbf{EgoDex}} & \crosscell{8}{\textbf{Physion}} \\
\cmidrule(lr){2-13}\cmidrule(l){14-21}
 & \crosscell{4}{ADE $\downarrow$} & \crosscell{4}{FDE $\downarrow$} & \crosscell{4}{Acc. (\%) $\uparrow$} & \crosscell{4}{Acc. (\%) $\uparrow$} & \crosscell{4}{ROC-AUC $\uparrow$} \\
\midrule
\crosslabel{None (V-JEPA + FM)} & \crosscell{4}{\crossbase{0.0719}} & \crosscell{4}{\crossbase{0.1013}} & \crosscell{4}{\crossbase{38.24}} & \crosscell{4}{\crossbase{73.92}} & \crosscell{4}{\crossbase{0.818}} \\
\addlinespace[2pt]
\crosslabel{DeepSeek} & \crosscell{4}{\crossval{0.0553}\crossgain{\downarrow}{0.0166}} & \crosscell{4}{\crossval{0.0801}\crossgain{\downarrow}{0.0212}} & \crosscell{4}{\crossval{\textbf{59.75}}\crossgain{\uparrow}{21.51}} & \crosscell{4}{\crossval{\textbf{79.67}}\crossgain{\uparrow}{5.75}} & \crosscell{4}{\crossval{\textbf{0.866}}\crossgain{\uparrow}{0.048}} \\
\crosslabel{Qwen} & \crosscell{4}{\crossval{\textbf{0.0552}}\crossgain{\downarrow}{0.0167}} & \crosscell{4}{\crossval{\textbf{0.0750}}\crossgain{\downarrow}{0.0263}} & \crosscell{4}{\crossval{57.60}\crossgain{\uparrow}{19.36}} & \crosscell{4}{\crossval{77.92}\crossgain{\uparrow}{4.00}} & \crosscell{4}{\crossval{0.863}\crossgain{\uparrow}{0.045}} \\
\specialrule{0.6pt}{4pt}{4pt}
\multirow{2}{*}[-1.3pt]{\crosslabel{\textbf{Reviewer}}} & \crosscell{10}{\textbf{Maze}} & \crosscell{10}{\textbf{MazeR}} \\
\cmidrule(lr){2-11}\cmidrule(l){12-21}
 & \crosscell{5}{S (\%) $\uparrow$} & \crosscell{5}{D $\downarrow$} & \crosscell{5}{S (\%) $\uparrow$} & \crosscell{5}{D $\downarrow$} \\
\midrule
\crosslabel{None (V-JEPA + FM)} & \crosscell{5}{\crossbase{84}} & \crosscell{5}{\crossbase{0.405}} & \crosscell{5}{\crossbase{84}} & \crosscell{5}{\crossbase{0.727}} \\
\addlinespace[2pt]
\crosslabel{DeepSeek} & \crosscell{5}{\crossval{\textbf{100}}\crossgain{\uparrow}{16}} & \crosscell{5}{\crossval{\textbf{0.373}}\crossgain{\downarrow}{0.032}} & \crosscell{5}{\crossval{\textbf{96}}\crossgain{\uparrow}{12}} & \crosscell{5}{\crossval{\textbf{0.461}}\crossgain{\downarrow}{0.266}} \\
\crosslabel{Qwen} & \crosscell{5}{\crossval{\textbf{100}}\crossgain{\uparrow}{16}} & \crosscell{5}{\crossval{0.397}\crossgain{\downarrow}{0.008}} & \crosscell{5}{\crossval{94}\crossgain{\uparrow}{10}} & \crosscell{5}{\crossval{0.511}\crossgain{\downarrow}{0.216}} \\
\bottomrule
\end{tabular}

\end{table*}

\noindent\textbf{Cross-model effectiveness.}
As shown in Table~\ref{tab:sup_cross_mllm}, both reviewers improve all
nine metrics over the architecture-matched flow baseline. Qwen-guided
refinement reduces EgoDex ADE and FDE by $0.0167$ and $0.0263$\,m,
respectively, while increasing joint accuracy by $19.36$ percentage
points. On Physion, it improves contact accuracy by $4.00$ points and
ROC-AUC by $0.045$. Both reviewers achieve $100\%$ success on Maze,
while Qwen attains $94\%$ on MazeR with a $0.216$ reduction in mean
terminal distance. The gains on unseen layouts, together with the
improvements in hand-trajectory forecasting and physical-event
prediction, show that effective outcome-guided refinement persists
across the two reviewer families.

\noindent\textbf{Why reviewer substitution is effective.}
JudgeGRFO derives group-relative preferences from outcome-level judgments of physical plausibility, semantic coherence and spatiotemporal consistency, reducing its dependence on reviewer-specific score calibration. Within-group softmax
cancels a shared additive scoring offset (Sec.~\ref{sec:sup_absolute}),
while geometric evidence and selective admission ground the
preferences in measurable outcomes and screen unreliable comparisons.
These properties provide a mechanism for integrating judgments from
different MLLM families through the same conditional flow-matching
objective. The consistent gains across trajectory forecasting,
physical-event prediction, and visual planning support the robustness
of this feedback interface to the two tested reviewer backbones.

\section{Optimization Dynamics with Revised Reviewer Feedback}
\label{sec:sup_training_curves}

\begin{figure*}[!t]

\centering
\includegraphics[trim=0bp 18bp 0bp 4bp,clip,width=.96\textwidth]{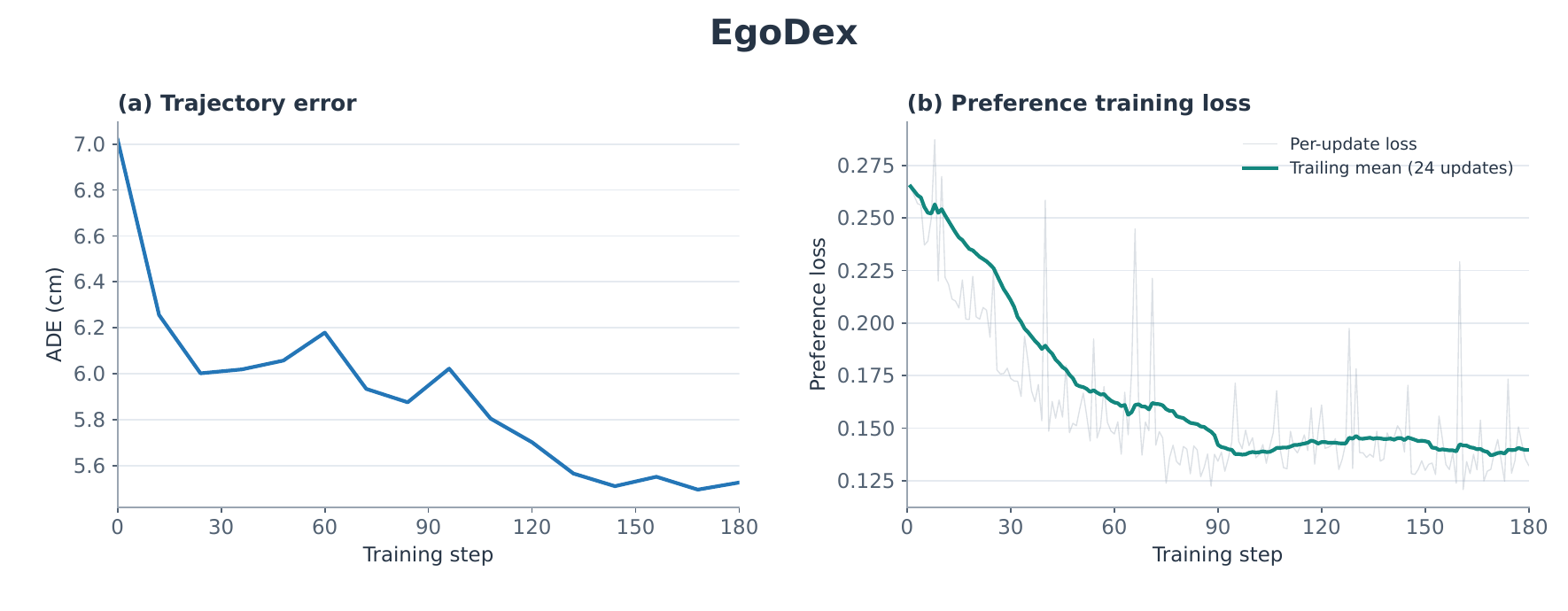}
\caption{\textbf{EgoDex training dynamics after reviewer-prompt refinement.}
(a) Hand-trajectory ADE declines over training steps. (b) The
per-update preference loss and its 24-update trailing mean decrease
and then stabilize. The concurrent trends connect the JudgeGRFO
optimization objective to improved trajectory predictions.}
\label{fig:sup_train_egodex}

\end{figure*}

\begin{figure*}[!t]

\centering
\includegraphics[trim=0bp 18bp 0bp 4bp,clip,width=.96\textwidth]{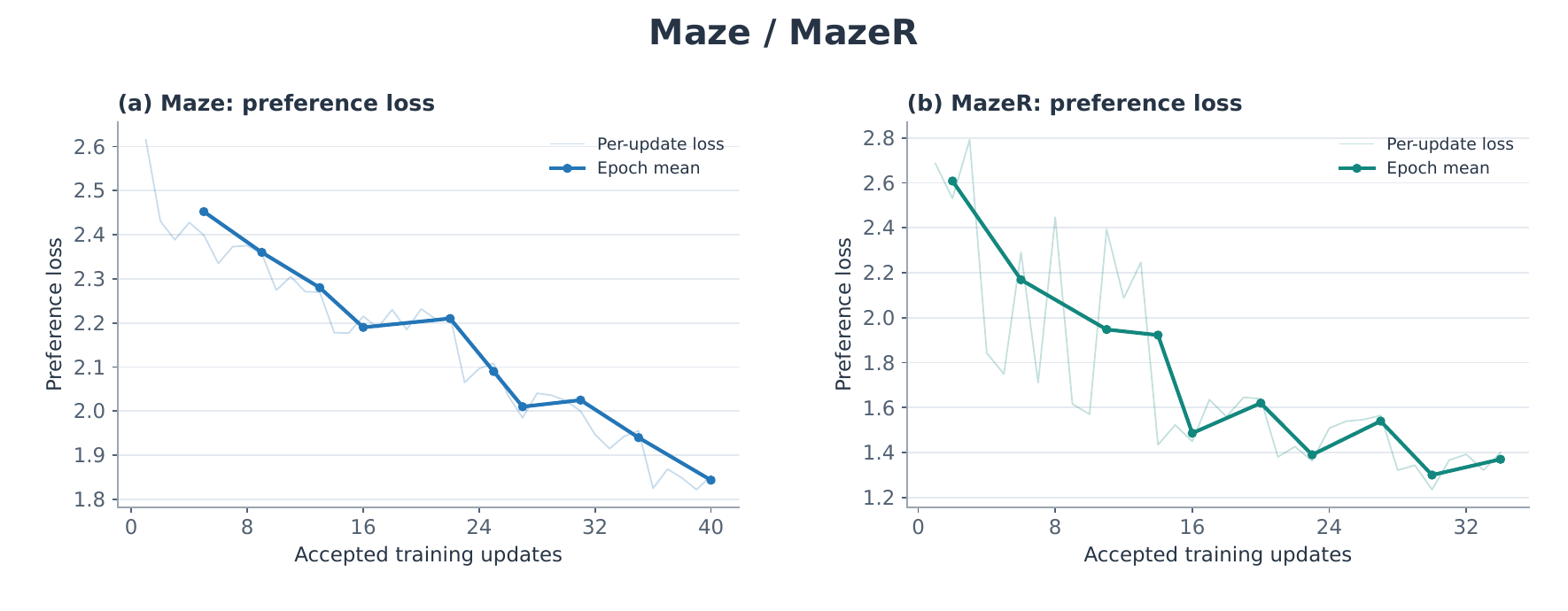}
\caption{\textbf{Maze and MazeR preference-loss trajectories.}
Thin lines show individual update losses; thick lines show the
feedback-training epoch means, positioned by cumulative accepted
updates. Both benchmarks
show sustained reduction of the JudgeGRFO optimization objective.}
\label{fig:sup_train_maze}

\end{figure*}

\begin{figure*}[!t]

\centering
\includegraphics[trim=0bp 24bp 0bp 4bp,clip,width=.98\textwidth]{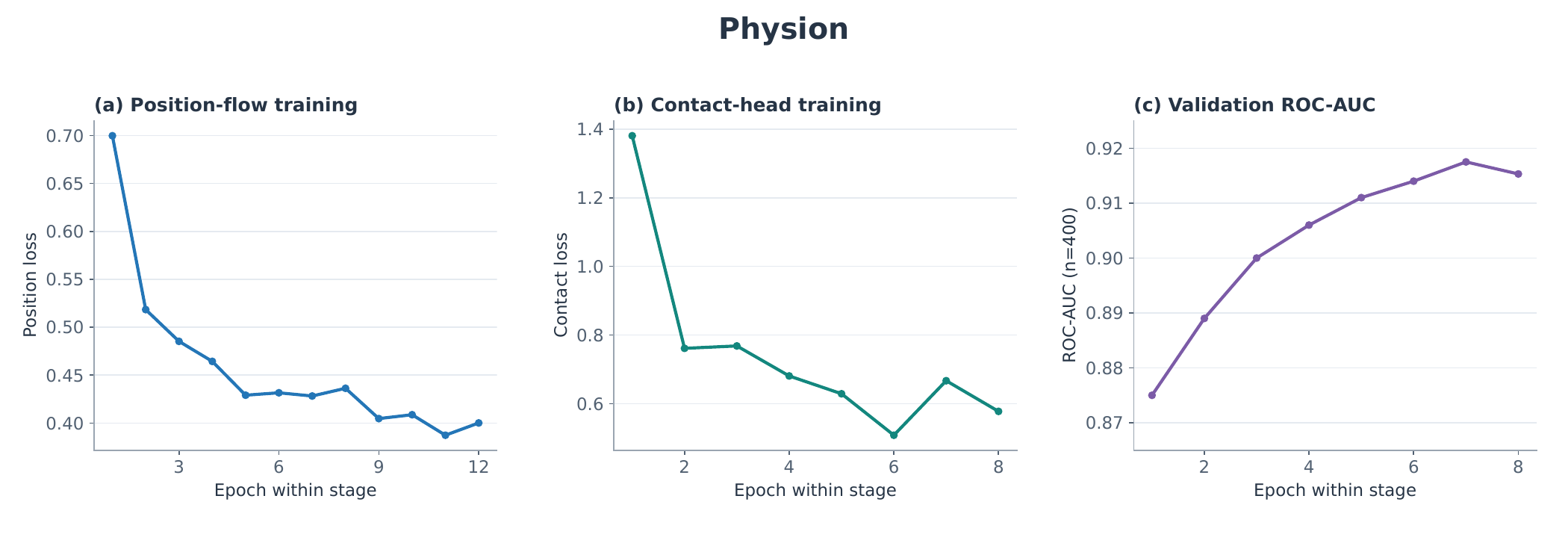}
\caption{\textbf{Physion position and contact-prediction training.}
(a) Position-flow loss during future-motion refinement;
(b) contact-head loss during readout fitting; and
(c) ROC-AUC on the 400-example validation subset used for training
monitoring. The main-paper $0.866$ ROC-AUC is measured separately on
the official test set.}
\label{fig:sup_train_physion}

\end{figure*}

We investigate the training dynamics of JudgeJEPA after refining the
multimodal review prompt. Its group-relative, reward-weighted flow
update, termed \emph{JudgeGRFO}, emphasizes higher-quality candidate
futures through the conditional velocity-regression objective in
Eq.~\eqref{eq:sup_wfm}. Figures~\ref{fig:sup_train_egodex}--
\ref{fig:sup_train_physion} report the resulting optimization
trajectories on EgoDex, Maze, MazeR, and Physion. The curves expose
both the reduction of feedback-guided training losses and, where
available, corresponding improvements in task-level predictive
metrics. We report approximate values directly from these curves;
the plots are preserved in their original vector form.

\subsection{EgoDex: progressive trajectory refinement}

Figure~\ref{fig:sup_train_egodex} jointly tracks prediction accuracy
and the feedback-learning objective. The 3D hand-trajectory ADE falls
from approximately $7.0$ to $5.5$\,cm over 180 training steps, an
overall reduction of about $21\%$. The sharp initial improvement is
followed by a slower refinement phase, with brief reversals that are
subsequently corrected. In parallel, the 24-update trailing mean of
the preference loss decreases from approximately $0.26$ to $0.14$,
stabilizing during later updates despite noisy individual losses.

The co-evolution of the two measures is particularly informative:
JudgeGRFO continues to reduce its preference-learning objective while
the predicted future hand trajectories move closer to the reference.
This alignment between optimization progress and geometric prediction
quality indicates that relative feedback is transferred into the
motion-prediction pathway and benefits future-state estimation.

\subsection{Maze and MazeR: optimization under sparse goal feedback}

Figure~\ref{fig:sup_train_maze} reports the optimization losses over
\emph{accepted training updates}, namely the candidate groups retained
by the semantic--geometric review gate. A thick-line point is the mean
loss of the accepted updates belonging to one feedback-training epoch;
its horizontal position is the cumulative accepted-update count at
that epoch. Thus the abscissa measures updates, while the aggregation
unit is a training epoch. In Maze, the epoch-averaged
preference loss decreases from approximately $2.45$ to $1.84$ across
40 accepted updates, a reduction of about $25\%$. In MazeR, the
corresponding loss decreases from approximately $2.60$ to $1.36$
across the recorded refinement trajectory, a reduction of nearly
$48\%$. Both settings exhibit a clear downward trend despite
non-monotonic individual updates.

These results establish that the feedback-weighted flow objective
remains trainable in goal-conditioned environments with heterogeneous
trajectory hypotheses. The sharper relative loss reduction in MazeR
also shows that the optimization signal is maintained under randomized
maze configurations. Because goal-reaching success is assessed by a
separate rollout protocol, these curves provide the complementary
training-stage evidence: consistent reduction of the learning
objective across both planning environments.

\subsection{Physion: dynamics learning and contact prediction}

Physion provides a complementary perspective because its downstream
objective concerns physical-contact events rather than coordinate
accuracy alone. Figure~\ref{fig:sup_train_physion}(a) shows the
position-flow loss decreasing from approximately $0.70$ to $0.40$
over 12 epochs. The contact-head loss in panel (b) decreases from
approximately $1.37$ to $0.58$ over eight epochs, despite a transient
increase near epoch~7. Most importantly, validation ROC-AUC in
panel (c) increases from approximately $0.875$ to $0.915$ on the
plotted 400-example validation set, peaking near $0.918$ at epoch~7.

Together, these trajectories connect optimization of predicted
future motion to stronger discrimination of subsequent contact
events. The decreasing losses demonstrate effective adaptation of
both the motion predictor and task readout, while validation ROC-AUC
tracks event-level prediction quality during training. The curve uses
a held-out, 400-example \emph{validation} subset (approximately $0.915$
at its final plotted point; peak $0.918$), whereas the main-paper
ROC-AUC of $0.866$ is obtained on the separate official \emph{test}
set. These are distinct evaluation splits and serve different roles:
training-stage monitoring versus final held-out benchmarking.
Across EgoDex and Physion, feedback refinement is accompanied by
improvements in the task-relevant monitoring metrics.

\section{Reviewer Instructions and Structured Outputs}
\label{sec:sup_prompts}

\noindent\textbf{Reviewer model and input protocol.}
The main experiments use the DeepSeek-V4.1-Flash-1017 multimodal
reviewer; Sec.~\ref{sec:sup_cross_mllm} additionally evaluates
Qwen3.8-Flash through the same review interface. In every benchmark,
judgments are generated during training
from visualizations of candidate futures. Reference outcomes from
training data are shown to ground the review in the target physical
event. Candidate identities are compared only within the same
scene and prediction horizon. Structured responses are parsed into
semantic scores or ordinal preferences before combination with
geometric evidence.

\subsection{EgoDex: hand-trajectory agreement and continuity}

The reviewer receives one candidate per image, with the
ground-truth future hand trajectory on the left and the candidate
prediction on the right. Trajectory color progresses from blue
(early) to red (late). The task-specific prompt requests a score in
$[0,1]$ based on reference agreement and trail continuity:

\par\noindent\begin{minipage}{\linewidth}
\begin{lstlisting}
Task: {task}. The left trail is the ground-truth future hands. The right trail is one prediction. Blue is earlier, near the present, and red is later. Score the prediction from 0 to 1 for how closely it follows the ground truth and how continuous the trail is. Jumps and broken trails score lower. JSON only:
{"score": ?, "evidence_sufficient": true,
 "reason": "fit and continuity"}
\end{lstlisting}
\end{minipage}\par

Malformed JSON is retried once. The returned assessments are
combined with the geometric evaluation to form relative preference
weights, after which the selection rule determines whether the group
contributes an update.

\subsection{Maze and MazeR: goal reaching and obstacle validity}

Each reviewer input contains two aligned views of the same maze:
the reference route on the left and a single candidate on the right.
The complete review instruction defines the visual landmarks,
goal-contact criteria, and scoring convention:

\begin{lstlisting}
You evaluate Maze/MazeR visual navigation.
Two panels show the same maze: LEFT is the
reference; RIGHT is the candidate. Score
RIGHT only. Alternative legal routes count.

Orange = walls; dark = legal corridors.
White dot/green ball = start.
GREEN OPEN RING = the only goal.
The path starts blue/purple and ends red.
Judge the entire path and the red tip.

crossed_wall: true only if the candidate
clearly enters orange; ignore edge artifacts.
in_ring: true only if the red tip CENTER
is inside the green goal ring.
overshoot: true only if the red tip passes
the goal in the SAME connected corridor.

Score (0-1):
0.00: Crosses a wall.
1.00: Reaches the goal collision-free.
0.78: Touches/stops just before the goal.
0.65: Overshoots on the same corridor.
0.60: Approaches along a correct branch.
0.45: Moderate legal progress.
0.30: Limited legal progress.
0.15: Wrong branch or dead end.
0.05: No useful progress or moves away.

Use corridor connectivity, not pixel
distance through walls. Penalize an
unnecessary detour by 0.03 (minor),
0.07 (substantial), or 0.10 (loops or
backtracking); apply at most one penalty.
Successful scores >= 0.90; other
collision-free scores < 0.82.

Output JSON only:
{"crossed_wall": false, "in_ring": false,
 "overshoot": false, "score": 0.45}
\end{lstlisting}

The semantic ordering is checked against geometric goal distance.
If its contrast or ranking consistency is insufficient, admissible
groups may use geometry-only weights. Groups without a goal-reaching
candidate, or without informative contrast after screening, are
excluded from group-relative refinement.

\subsection{Physion: event-sensitive four-way ranking}

The Physion reviewer compares all four forecasts jointly. The
full instruction specifies the observation and reference panels,
physical-event criteria, tie handling, and structured output:

\begin{lstlisting}
You are a visual physics evaluator specializing in future-event prediction.
The top row is the observed scene. The middle row is the ground-truth future; each cyan ring is the red agent at that time.
The bottom row shows four forecasts, A B C D, of the same red agent. Cyan rings are the truth. Filled dots and the connecting line are that candidate's forecast, blue early and red at t4.
RED is the agent. YELLOW is the patient. Red resting on a green support above a yellow floor is not red-yellow contact.
Choose which candidate best reproduces the physically significant events in the ground-truth future: contact, collision, support, containment, and the order of those changes.
Do not score pixel distance. Allow ties. Abstain if the dots or rings cannot be compared.
Return JSON only:
{"abstain": false, "abstain_reason": "", "ranking_tiers": [["B"], ["A", "C"], ["D"]], "candidate_assessments": [{"id": "A", "event_fidelity": "high", "major_event_error": "", "evidence": ""}, {"id": "B", "event_fidelity": "high", "major_event_error": "", "evidence": ""}, {"id": "C", "event_fidelity": "medium", "major_event_error": "", "evidence": ""}, {"id": "D", "event_fidelity": "low", "major_event_error": "", "evidence": ""}], "reason": ""}
If abstain is true, ranking_tiers must be [].
\end{lstlisting}

Ranking tiers are converted into comparable semantic preferences,
then combined with the geometric assessment. Abstentions and
invalid structured responses do not produce preference updates.
For valid responses, groups with strongly opposed semantic and
geometric rankings (Spearman $<-0.5$) are rejected.

\ifqualfigs
\section{Qualitative Prediction and Planning Cases}
\label{sec:sup_cases}

We visualize predictions under the same scene context to connect
the improvements in Tables~\ref{tab:sup_complementarity} and the
main-paper benchmarks with concrete physical behavior.

\par\medskip\noindent\begin{minipage}{\linewidth}\captionsetup{type=figure}
\centering
\includegraphics[width=0.84\linewidth]{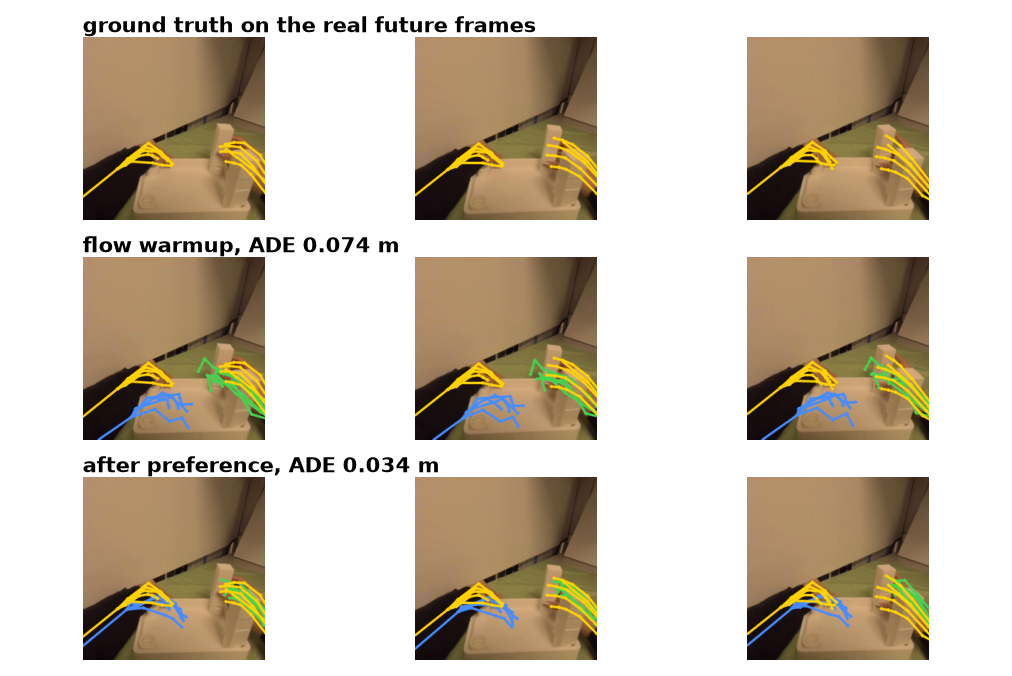}
\caption{\textbf{EgoDex: improved hand--object interaction.}
Top: ground-truth trajectories on future frames. Middle: flow
warm-up (ADE $0.074$ m), with hand motion displaced from the
interaction region. Bottom: JudgeJEPA (ADE $0.034$ m), aligning
more closely with contact-stage motion. Yellow denotes the
reference motion; blue and green denote predictions.}
\label{fig:sup_egodex}
\end{minipage}\par\medskip

\noindent\textbf{EgoDex (Fig.~\ref{fig:sup_egodex}).}
The refinement improves ADE from 0.074 m to 0.034 m in
the illustrated sequence. The change is concentrated around the
hand--object interaction rather than a uniform offset over the
whole trajectory. The example makes visible the distinction
between averaging coordinate errors and preserving a physically
meaningful motion phase.

\par\medskip\noindent\begin{minipage}{\linewidth}\captionsetup{type=figure}
\centering
\includegraphics[width=\linewidth]{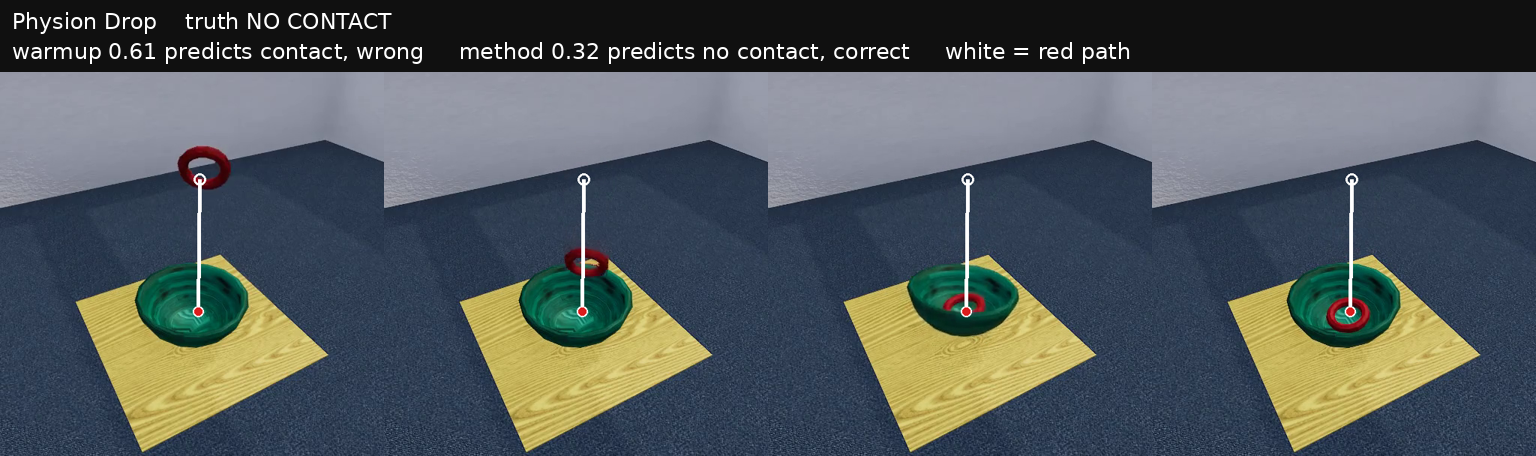}
\caption{\textbf{Physion: a corrected physical-contact decision.}
The recorded sequence contains no red--yellow target contact.
The flow warm-up model assigns contact probability $0.61$ and
produces a false positive, whereas JudgeJEPA assigns $0.32$ and
predicts no contact correctly. The white trace indicates the
recorded red-object trajectory. Event-level review distinguishes
object containment and support from the target contact label.}
\label{fig:sup_physion}
\end{minipage}\par\medskip

\noindent\textbf{Physion (Fig.~\ref{fig:sup_physion}).}
The warm-up model incorrectly predicts target contact. After
feedback refinement, the predicted probability moves below the
classification threshold, correctly distinguishing the red
agent's movement into green support from contact with the
yellow target.

\par\medskip\noindent\begin{minipage}{\linewidth}\captionsetup{type=figure}
\centering
\begin{subfigure}[t]{0.47\linewidth}
 \centering
 \includegraphics[width=\linewidth]{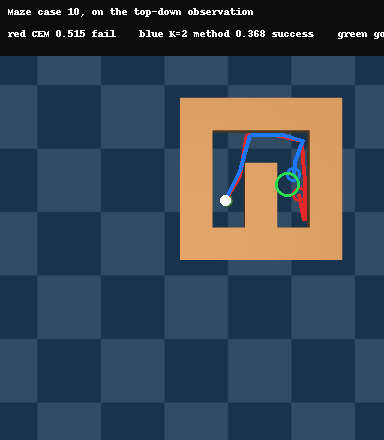}
 \caption{Maze, example 10: red CEM, $D=0.515$ (failure); blue
 JudgeJEPA, $D=0.368$ (success).}
 \label{fig:sup_maze}
\end{subfigure}\hfill
\begin{subfigure}[t]{0.47\linewidth}
 \centering
 \includegraphics[width=\linewidth]{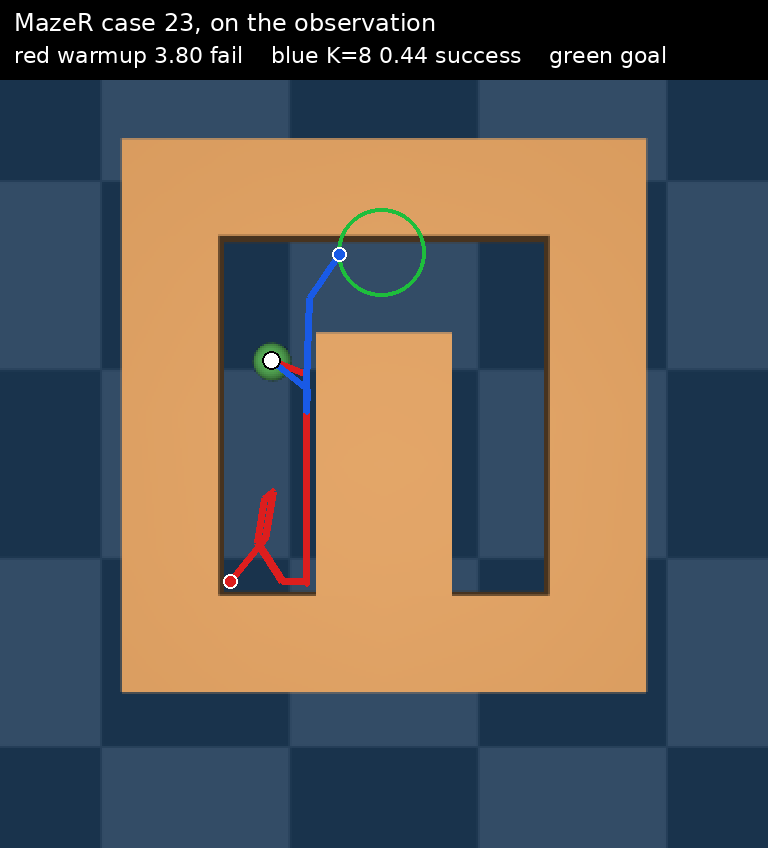}
 \caption{MazeR, example 23: red flow warm-up,
 $D=3.80$ (failure); blue JudgeJEPA,
 $D=0.44$ (success).}
 \label{fig:sup_mazer}
\end{subfigure}
\caption{\textbf{Visual-goal planning in Maze and MazeR.}
Trajectories are overlaid on the corresponding observation,
with the green ring denoting the goal region. Both panels
compare methods under the same start and goal within their
respective scene. The displayed candidate-group sizes are
annotated explicitly, independently of the $K=4$ main-table
configuration.}
\label{fig:sup_planning}
\end{minipage}\par\medskip

\noindent\textbf{Maze and MazeR (Fig.~\ref{fig:sup_planning}).}
The blue trajectories reach the goal in both displayed scenes,
whereas the red comparators terminate outside the goal or
follow an unproductive route. In MazeR, the example highlights
how feedback-refined conditioning supports a feasible turn
toward the goal under a randomized obstacle layout.
\fi

\section{Admission-Threshold Diagnostics}
\label{sec:sup_thresholds}

The group gate introduces an interpretable trade-off between
feedback coverage and the evidence required to admit a
comparison. The following diagnostics are recomputed from
recorded reviewer outputs and do not involve retraining
the predictive model.

\par\medskip\noindent\begin{minipage}{\linewidth}\captionsetup{type=table}
\centering
\caption{Physion: retained fraction among the same 64 recorded
groups under alternative Spearman rejection thresholds. The
reported training configuration uses the threshold $-0.5$.}
\label{tab:sup_physthreshold}
\small
\begin{tabularx}{\linewidth}{@{}Xrr@{}}
\toprule
Reject when Spearman $< t$ & Retained / 64 & Retained (\%) \\
\midrule
$t=-1.0$ & 64 & 100.0 \\
$t=-0.8$ & 61 & 95.3 \\
$t=\mathbf{-0.5}$ (used) & \textbf{47} & \textbf{73.4} \\
$t=0$ & 32 & 50.0 \\
$t=0.5$ & 18 & 28.1 \\
\bottomrule
\end{tabularx}
\end{minipage}\par\medskip

\par\medskip\noindent\begin{minipage}{\linewidth}\captionsetup{type=table}
\centering
\caption{Maze/MazeR semantic-evidence retention versus the rank
threshold, among recorded groups with semantic-score range $\geq0.2$.
The denominators (46/59) define a conditional diagnostic subset;
these counts are not final group admissions (40/80 and 34/80 in
Table~\ref{tab:sup_admission}). Geometry-only fallback permits an
admitted group to contribute even when its semantic ranking is not
retained.}
\label{tab:sup_mazethreshold}
\small
\begin{tabularx}{\linewidth}{@{}Xrr@{}}
\toprule
Minimum rank correlation & Maze (of 46) & MazeR (of 59) \\
\midrule
$0$ & 36 & 40 \\
$\mathbf{0.5}$ (used) & \textbf{27} & \textbf{20} \\
$0.8$ & 23 & 17 \\
\bottomrule
\end{tabularx}
\end{minipage}\par\medskip

These records quantify how stricter evidence requirements affect
feedback coverage. In Physion, the selected rejection cutoff retains
47/64 reviewed groups. For Maze/MazeR, the threshold controls which
rankings retain the \emph{semantic component}, within the diagnostic
subsets of 46 and 59 groups. The 27/46 and 20/59 semantic-retention
counts at $0.5$ should not be equated with the 40/80 and 34/80 final
training admissions: the latter additionally apply goal-reaching and
contrast criteria, while groups whose semantic ranking is not retained
may still update using geometric feedback. The two tables therefore
audit distinct, complementary stages of selective refinement.

\section{Evaluation Protocols and Practical Considerations}
\label{sec:sup_protocol}

\noindent\textbf{Backbones and controlled comparisons.}
EgoDex and Physion follow the V-JEPA 2 backbone setting;
Maze/MazeR follow the V-JEPA 2.1 setting. Within each
benchmark, controlled variants use the same visual backbone.
The V-JEPA + flow-matching model is the central generative
baseline, distinguishing the contribution of outcome feedback
from the representation and flow architecture itself. The
SDE-based ratio-GRPO variant follows the same benchmark
evaluation protocol but applies a different feedback update.

\noindent\textbf{Evaluation interfaces.}
EgoDex reports 3D average/final displacement error in meters
and joint accuracy within 5 cm. Physion reports physical-contact
classification accuracy and ROC-AUC; the 400-example validation subset
monitors contact-head training, whereas the official test split supplies
the final result (ROC-AUC $0.866$). Maze and MazeR report goal-reaching
success and terminal distance, with MazeR using held-out randomized
obstacle layouts. The training reference future is used exclusively
for supervision and review, never as a test-time input. For Physion,
review-based position-prediction refinement precedes fitting the
contact readout using the resulting visual predictor.

\noindent\textbf{Training and deployment.}
The reported experiments used one NVIDIA H200 GPU. Table
\ref{tab:sup_cost} summarizes the measured warm-up and
feedback-refinement times available for three task settings.
The principal additional computation occurs during training,
where candidate futures are reviewed and weighted; online
MLLM calls are absent at deployment.

\par\medskip\noindent\begin{minipage}{\linewidth}\captionsetup{type=table}
\centering
\caption{Reported training times on a single H200 GPU.
Times are approximate; the Physion contact-head fitting
stage adds about 1.2 hours.}
\label{tab:sup_cost}
\small
\begin{tabularx}{\linewidth}{@{}Xrr@{}}
\toprule
Benchmark & Flow warm-up (h) & Feedback refinement (h) \\
\midrule
Maze & 2.3 & 5.1 \\
MazeR & 0.25 & 6.2 \\
Physion & 0.5 & 1.0 \\
\bottomrule
\end{tabularx}
\end{minipage}\par\medskip

\noindent\textbf{Synthesis.}
The supplementary analyses connect feedback quality to the
learning mechanism. Within each group, observable futures
support semantic and geometric comparison; selective admission
removes conflicting or non-discriminative judgments; and
reward-weighted flow matching transfers the resulting
preferences to a visual predictor through its conditioning.
The examples show how this supervision can improve
contact-stage motion, physical-event classification, and
goal-directed planning while preserving an inference-time
interface that uses only observed context.

\end{document}